\documentclass[10pt,twocolumn,letterpaper]{article}

\usepackage[pagenumbers]{cvpr} 

\usepackage{xspace}
\newcommand{\oursolver}{1AC-shift\xspace}

\newcommand{\RR}{\mathbb{R}}

\usepackage{pgfplots}
\pgfplotsset{compat=1.16}
\usepgfplotslibrary{groupplots}
\usetikzlibrary{calc}

\definecolor{cvprblue}{rgb}{0.21,0.49,0.74}
\usepackage[pagebackref,breaklinks,colorlinks,allcolors=cvprblue]{hyperref}

\def\paperID{229} 
\def\confName{3DV\xspace}
\def\confYear{2027\xspace}

\title{Relative Pose and Shift from a Single Affine Correspondence and Monodepth}

\author{Petr Hruby\\
KTH Royal Institute of Technology,\\
Brinellv\"agen 8, 114 28 Stockholm, Sweden\\
{\tt\small petrh@kth.se}
\and
Daniel Barath\\
Department of Computer Science, ETH Z\"urich\\
R\"amistrasse 101, 8006 Z\"urich, Switzerland\\
{\tt\small danielbela.barath@inf.ethz.ch}
}

\begin{document}
\maketitle
\begin{abstract}
Estimating the relative pose of two cameras is a fundamental problem in computer vision. It is
usually solved inside RANSAC, whose iteration count grows exponentially with the
sample size, making smaller samples valuable. The calibrated problem requires five point
correspondences, but fewer suffice once a correspondence carries more than the position of a
single point, as with affine correspondences or monocular depth. Combining both sources
reduces the sample to a single correspondence. We revisit this idea for modern monocular
estimators, whose depth is estimated as the $z$ coordinate of the scene point and is often
defined only up to a per-image scale and shift. We recover both together with the pose. Our
solver is closed-form and runs in $415$\,ns on average. On synthetic and real data, it matches
or outperforms the state of the art while running three to twenty times faster. The code is at \url{github.com/petrhruby97/1AC-shift}.
\end{abstract}    
\section{Introduction}
\label{sec:intro}

Estimating the relative pose of two cameras is a fundamental problem in computer
vision and robotics, with applications in structure-from-motion~\cite{schonberger2016colmap,
agarwal2011rome, heinly2015reconstructing}, simultaneous localization and mapping
(SLAM)~\cite{murartal2015orbslam, engel2014lsdslam, campos2021orbslam3}, visual
localization~\cite{sarlin2019hloc, lynen2020largescale, panek2022meshloc}, visual
odometry~\cite{nister2004visual, nister2006visual} and multi-view
stereo~\cite{furukawa2015tutorial, furukawa2010internetscale}. We address the
calibrated case, in which the focal lengths and the principal point are known, and,
following common practice~\cite{chum2003epipolar,
nister2004}, assume a pinhole camera without radial distortion.

The pose is usually recovered from point correspondences (PCs) alone. A calibrated
pair has five degrees of freedom (DoF) and a PC constrains one of them, so the minimal problem has five PCs~\cite{nister2004}. Since feature matching contains mismatches, minimal solvers run
inside RANSAC~\cite{fischler1981ransac}, whose iteration count is exponential in the
sample size. Sampling fewer correspondences is therefore beneficial.
This is only possible if a correspondence encodes more than the position of a single
scene point.

An affine correspondence (AC), a point pair together with the local linearization
of the image-to-image map around it, constrains three DoF instead of
one, so two ACs suffice. 
A dense matcher, like RoMa~\cite{edstedt2024roma} predicts a warp field whose Jacobian is the affine matrix, making the AC more practical than when they were first proposed.


\begin{figure}
    \centering
    \includegraphics[width=0.9\linewidth]{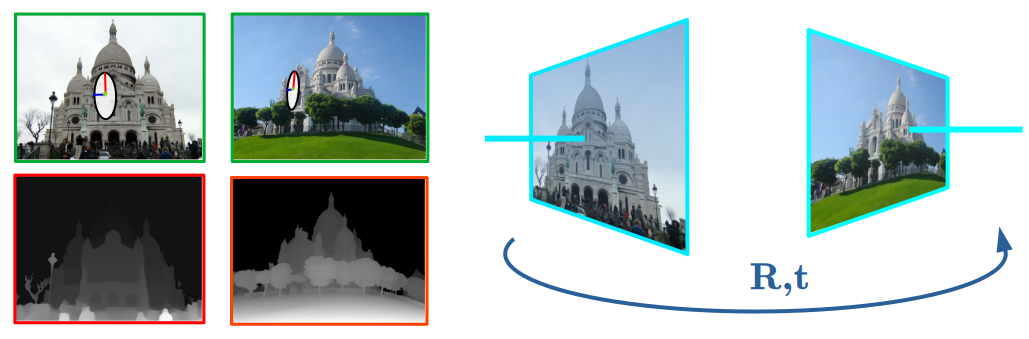}
    \caption{We use a \textcolor{green!50!black}{single affine correspondence} \textit{(top left)} and the \textcolor{red}{monocular depth map} \textit{(bottom left)} to estimate the \textcolor{blue}{relative pose} \textit{(right)} between two cameras. The images are from~\cite{jin2021image}. }
    \label{fig:teaser}
\end{figure}

Another source of information is monocular depth. Many state-of-the-art networks predict non-metric depth: they
are trained with scale- and shift-invariant losses, so their output is related to the
true depth by an unknown per-image affine map~\cite{ranftl2022midas, ranftl2021dpt,
yang2024depthanythingv1, yang2024depthanything, ke2024marigold, fu2024geowizard,
yin2021leres, wang2025moge}. Even networks trained for metric depth are not perfectly
consistent with it, and modelling the affine correction improves the estimated pose in
that case as well~\cite{yu2025madpose}. Estimating the scale and the shift jointly
with the pose is thus preferable whichever network supplies the depth. Over time, the
predicted quantity has changed: the Make3D era regressed the Euclidean distance from
the camera center~\cite{saxena2005learning, saxena2008depth, saxena2009make3d},
whereas essentially every network since~\cite{eigen2014depth, eigen2015predicting}
predicts the $z$ coordinate of the point in the camera frame. The two
parameterisations impose different constraints on the pose and require different
solvers.

Combining both sources reduces the minimal sample size to a single correspondence. Such
solvers exist~\cite{DBLP:conf/eccv/EichhardtB20, DBLP:conf/eccv/HrubyPB24}, but they
assume Euclidean-distance depth with a zero shift. We combine this idea with a z-depth and an unknown shift, making the solver better suitable for modern estimators.

\paragraph{Related Work}
Early work on affine correspondences approximated an AC by three nearby PCs, and
recovered the epipolar geometry from three ACs in the uncalibrated and from two in
the calibrated case~\cite{chum2003epipolar, DBLP:conf/icpr/PerdochMC06}. The exact
constraints an AC imposes on the essential and the fundamental matrix were later
derived~\cite{DBLP:conf/visapp/BarathMH15, DBLP:journals/cviu/BentolilaF14,
DBLP:conf/cvpr/Raposo016}, yielding exact two-AC
solvers~\cite{DBLP:journals/tip/BarathH18}, and extended to general central
cameras~\cite{DBLP:conf/eccv/EichhardtC18}. A partial affine frame comes for free
from a scale- and rotation-covariant detector such as SIFT~\cite{lowe2004sift}, and
such simplified correspondences solve the relative pose from
three~\cite{liwicki2017scale} or approximately from two~\cite{barath2022sift} correspondences. A single
AC suffices once the motion has fewer degrees of freedom, \eg under planar
motion~\cite{hajder2020planar} or a known vertical
direction~\cite{guan2020minimal}. Most recently, seven ACs were used for rolling
shutter relative pose~\cite{Barath2026RollingShutter}.

A parallel line of work reduces the sample size using monocular depth. The earliest
such solvers consume only \emph{relative} depths, approximated from SIFT
scales~\cite{liwicki2017scale} or predicted by a dedicated
network~\cite{astermark2024fast}, and require three correspondences; a two-point
variant~\cite{barath2022depth} is rank-deficient for rigid
alignments~\cite{yu2025madpose}, and the fundamental matrix has been treated
likewise~\cite{ding2025fundamental}. These formulations use only a fraction of what a
depth map provides. Two recent families instead lift each correspondence to a 3D--3D
correspondence and model the depth calibration explicitly:
MADPose~\cite{yu2025madpose} estimates the pose jointly with a per-image affine
correction of the depth, and RePoseD~\cite{kocurvik2025reposed} derives a solver for
each combination of known and unknown scale and shift. With an unknown scale and
shift, the calibrated problem has nine degrees of freedom -- the rotation, a
translation whose length is no longer unconstrained, the relative scale and the two shifts --
and a depth-lifted correspondence supplies three constraints, so both require three
correspondences.

Only two methods combine both sources. The calibrated pose from a single AC and a monocular depth map is solved in~\cite{DBLP:conf/eccv/EichhardtB20}, and the idea is extended to the semi-calibrated case in~\cite{DBLP:conf/eccv/HrubyPB24}. Both parameterise the depth as the Euclidean distance from the camera
center, instead of the z-depth, and estimate a scale only, treating the shift as zero. Our work continues this
line without these two restrictions.

\paragraph{Contributions}
We propose \oursolver, a minimal solver that estimates the calibrated relative pose
from a \emph{single} affine correspondence and a monocular depth whose scale and
shift are unknown. Our contributions are the following:
\begin{itemize}
    \item The first minimal solver for the calibrated relative pose from a single
    affine correspondence and a monocular depth with an unknown scale and shift. It
    is closed-form and returns four solutions.
    %
    %
    \item An evaluation on synthetic data and on ScanNet~\cite{dai2017scannet},
    PhotoTourism~\cite{jin2021image}, KITTI~\cite{geiger2012kitti} and
    EuRoC~\cite{burri2016euroc}, in which the
    solver matches or outperforms the SotA at a fraction of the runtime.
\end{itemize}
\cref{sec:minimal} derives the minimal solver, \cref{sec:method} obtains affine
correspondences and depth gradients from a dense matcher and refines the estimate
over all inliers, and \cref{sec:synthetic} and \cref{sec:experiments} report the
synthetic and the real-world evaluation.
\section{Minimal Solver}
\label{sec:minimal}

In this section, we introduce the minimal solver for estimating the relative pose between two calibrated cameras from a single affine correspondence and a monocular depth with an unknown scale and shift.

Let us have two cameras with poses $\mathbf{R}_1, \mathbf{t}_1$ and $\mathbf{R}_2, \mathbf{t}_2$, where $\mathbf{R}_i \in SO(3)$, $\mathbf{t}_i \in \RR^3$. A 3D point $\mathbf{X} \in \RR^3$ projects into the first camera at $\mathbf{u}_1 = \begin{bmatrix} u_1 & v_1 & 1 \end{bmatrix}^T$ and into the second camera at $\mathbf{u}_2 = \begin{bmatrix} u_2 & v_2 & 1 \end{bmatrix}^T$. Then, there holds
\begin{equation}
    D_1\mathbf{u_1} = \mathbf{R}_1 \mathbf{X} + \mathbf{t}_1, \quad D_2\mathbf{u_2} = \mathbf{R}_2 \mathbf{X} + \mathbf{t}_2, \label{eq:projection}
\end{equation}
where $D_1, D_2 \in \RR$ are z-depths of the points $\mathbf{u}_1$, $\mathbf{u}_2$.

Many monocular depth estimators, such as~\cite{ranftl2022midas, ranftl2021dpt, yang2024depthanythingv1, ke2024marigold, fu2024geowizard, yin2021leres, wang2025moge}, only estimate the depth $d_1$, $d_2$ up to an unknown scale $\alpha_i$ and shift $s_i$ per image, and the true metric depth is
\begin{equation}
    D_1 = \alpha_1 (d_1 + s_1), \quad D_2 = \alpha_2 (d_2 + s_2).
\end{equation}
As the relative pose can only be estimated up to the common rotation, translation, and scale, we fix the gauge freedom by setting $\mathbf{R}_1 = \mathbf{I}$, $\mathbf{t}_1 = \mathbf{0}$, and $\alpha_1 = 1$, and omit the index at $\mathbf{R}_2$, $\mathbf{t}_2$, $\alpha_2$. Then, constraint \eqref{eq:projection} becomes
\begin{equation}
    (d_1 + s_1) \mathbf{u_1} = \mathbf{X}, \quad \alpha (d_2 + s_2) \mathbf{u_2} = \mathbf{R} \mathbf{X} + \mathbf{t} \label{eq:projection2}
\end{equation}
The 3D point $\mathbf{X}$ can be expressed from \eqref{eq:projection2} as
\begin{equation}
    \begin{split}
        \mathbf{X} = (d_1 + s_1) \mathbf{u}_1, \\
        \mathbf{X} = \alpha (d_2 + s_2) \mathbf{R}^T \mathbf{u_2} - \mathbf{R}^T \mathbf{t}, \label{eq:projection3}
    \end{split}
\end{equation}
giving a constraint
\begin{equation}
    (d_1 + s_1) \mathbf{u}_1 = \alpha (d_2 + s_2) \mathbf{R}^T \mathbf{u_2} - \mathbf{R}^T \mathbf{t}. \label{eq:constraint_point}
\end{equation}

\paragraph{Derivatives of the 3D point} With the knowledge of the \textit{continuous} depth maps $d_1(\mathbf{u_1})$, $d_2(\mathbf{u_2})$ assigning the monocular depth to every 2D point $\mathbf{u_1}, \mathbf{u}_2$, which can be obtained \textit{e.g.} by interpolating the predicted depth, we can construct maps $\mathbf{X}_1: \RR^2 \mapsto \RR^3$, $\mathbf{X}_2: \RR^2 \mapsto \RR^3$ assigning a 3D point to every 2D point from \eqref{eq:projection3} as
\begin{equation}
    \mathbf{X}_1(\mathbf{u}_1) = (d_1(\mathbf{u}_1) + s_1) \mathbf{u}_1,
\end{equation}
\begin{equation}
    \mathbf{X}_2(\mathbf{u}_2) = \alpha (d_2(\mathbf{u}_2) + s_2) \mathbf{R}^T \mathbf{u}_2 - \mathbf{R}^T \mathbf{t}.
\end{equation}
We can compute the derivatives of $\mathbf{X}_1(\mathbf{u_1})$, $\mathbf{X}_2(\mathbf{u}_2)$ with respect to the $u$ and $v$ coordinates of the 2D points as
\begin{equation}
\begin{split}
    \frac{\partial \mathbf{X}_1}{\partial u_1} = \frac{\partial d_1}{\partial u_1} \mathbf{u}_1 + (d_1(\mathbf{u_1})+s_1) \mathbf{e}_1,\\
    \frac{\partial \mathbf{X}_1}{\partial v_1} = \frac{\partial d_1}{\partial v_1} \mathbf{u}_1 + (d_1(\mathbf{u_1})+s_1) \mathbf{e}_2,\\
    \frac{\partial \mathbf{X}_2}{\partial u_2} = \alpha \frac{\partial d_2}{\partial u_2}   \mathbf{R}^T \mathbf{u}_2 + \alpha (d_2(\mathbf{u_2})+s_2) \mathbf{R}^T \mathbf{e}_1,\\
    \frac{\partial \mathbf{X}_2}{\partial v_2} = \alpha \frac{\partial d_2}{\partial v_2} \mathbf{R}^T \mathbf{u}_2 + \alpha (d_2(\mathbf{u_2})+s_2) \mathbf{R}^T \mathbf{e}_2,
\end{split}
\end{equation}
where $\mathbf{e_1}$ and $\mathbf{e}_2$ are the first and the second vector of the standard basis of $\RR^3$. Then, we can calculate the derivative of $\mathbf{X}_i(\mathbf{u_i}), i 
\in \{1,2\}$ in the direction $\mathbf{m} \in \RR^2$ as $\begin{bmatrix} \frac{\partial \mathbf{X}_i}{\partial u_i} \ \frac{\partial \mathbf{X}_i}{\partial v_i} \end{bmatrix} \mathbf{m}$.

\paragraph{Affine correspondences and derivatives of the 3D point.}
The affine transformation $\mathbf{A} \in \RR^{2.2}$ describes, how does the first image warp onto the second image in the infinitesimal vicinity of the point correspondence $(\mathbf{u}_1, \mathbf{u}_2)$. Namely, the point obtained by infinitesimally perturbing $\mathbf{u_1}$ in the direction of $\mathbf{m} \in \RR^2$ is in correspondence with the point obtained by infinitesimally perturbing $\mathbf{u}_2$ in the direction $\mathbf{A} \mathbf{m}$. Therefore, the derivative of $\mathbf{X}_1(\mathbf{u}_1)$ in the direction of $\mathbf{m}$ is equal to the derivative of $\mathbf{X}_2(\mathbf{u}_2)$ in the direction of $\mathbf{A}\mathbf{m}$, which leads to the following equation:
\begin{equation}
    \begin{bmatrix} \frac{\partial \mathbf{X}_1}{\partial u_1} \ \frac{\partial \mathbf{X}_1}{\partial v_1} \end{bmatrix} \mathbf{m} = \begin{bmatrix} \frac{\partial \mathbf{X}_2}{\partial u_2} \ \frac{\partial \mathbf{X}_2}{\partial v_2} \end{bmatrix} \mathbf{A} \mathbf{m}.
\end{equation}
By choosing different directions $\mathbf{m}$, we can obtain different constraints, two of which are independent. We pick the two canonical directions, leading to the following constraints:
\begin{equation}
    \frac{\partial \mathbf{X}_1}{\partial u_1} = \mathbf{A}_{1,1} \frac{\partial \mathbf{X}_2}{\partial u_2} + \mathbf{A}_{2,1} \frac{\partial \mathbf{X}_2}{\partial v_2},\label{eq:derivative_constraint_1}
\end{equation}
\begin{equation}
    \frac{\partial \mathbf{X}_1}{\partial v_1} = \mathbf{A}_{1,2} \frac{\partial \mathbf{X}_2}{\partial u_2} + \mathbf{A}_{2,2} \frac{\partial \mathbf{X}_2}{\partial v_2}. \label{eq:derivative_constraint_2}
\end{equation}
These equations can be used alongside \eqref{eq:constraint_point} to estimate the relative pose between the two cameras.

\paragraph{Minimal solver} Now, we are going to describe the minimal solver. The known measurements are $\mathbf{u}_1, \mathbf{u}_2, \mathbf{A}, d_1(\mathbf{u}_1), d_2(\mathbf{u}_2)$, and the goal is to estimate the variables $\mathbf{R}, \mathbf{t}, \alpha, s_1, s_2$ from a single affine correspondence and the monocular depth maps. According to Macaulay2 \cite{M2}, this problem is minimal, and it has 8 solutions.
First, we notice that the equations \eqref{eq:derivative_constraint_1}, \eqref{eq:derivative_constraint_2} have the form
\begin{equation}
    \mathbf{v}_1 + s_1 \mathbf{w}_1 = \alpha \mathbf{R}^T (\mathbf{v}_3 + s_2 \mathbf{w}_3), \label{eq:alpha_R_1}
\end{equation}
\begin{equation}
    \mathbf{v}_2 + s_1 \mathbf{w}_2 = \alpha \mathbf{R}^T (\mathbf{v}_4 + s_2 \mathbf{w}_4),  \label{eq:alpha_R_2}
\end{equation}
where the vectors $\mathbf{v}_1, \ldots, \mathbf{v}_4$, $\mathbf{w}_1, \ldots, \mathbf{w}_4 \in \RR^3$ can be constructed from the known measurements.

Similarly to \cite{DBLP:conf/eccv/HrubyPB24}, we eliminate the rotation $\mathbf{R}$ and the scale $\alpha$ from \eqref{eq:alpha_R_1}, \eqref{eq:alpha_R_2} by requiring that the angle and the norm ratio between $\mathbf{v}_1 + s_1 \mathbf{w}_1$ and $\mathbf{v}_2 + s_1 \mathbf{w}_2$ match those between $\mathbf{v}_3 + s_2 \mathbf{w}_3$ and $\mathbf{v}_4 + s_2 \mathbf{w}_4$. This leads to the following equations in $s_1$, $s_2$:
\begin{equation}
\begin{split}
    (\mathbf{v}_1 + s_1 \mathbf{w}_1)^T(\mathbf{v}_2 + s_1 \mathbf{w}_2) \cdot (\mathbf{v}_4 + s_2 \mathbf{w}_4)^T{}\\
    (\mathbf{v}_4 + s_2 \mathbf{w}_4) - (\mathbf{v}_2 + s_1 \mathbf{w}_2)^T(\mathbf{v}_2 + s_1 \mathbf{w}_2) \cdot{}\\
    (\mathbf{v}_3 + s_2 \mathbf{w}_3)^T(\mathbf{v}_4 + s_2 \mathbf{w}_4) = 0,
\end{split}
\label{eq:s1s2a}
\end{equation}
\begin{equation}
\begin{split}
    (\mathbf{v}_1 + s_1 \mathbf{w}_1)^T(\mathbf{v}_1 + s_1 \mathbf{w}_1)\cdot(\mathbf{v}_4 + s_2 \mathbf{w}_4)^T{}\\
    (\mathbf{v}_4 + s_2 \mathbf{w}_4) - (\mathbf{v}_2 + s_1 \mathbf{w}_2)^T(\mathbf{v}_2 + s_1 \mathbf{w}_2){}\\
    \cdot (\mathbf{v}_3 + s_2 \mathbf{w}_3)^T(\mathbf{v}_3 + s_2 \mathbf{w}_3) =0.
\end{split}
\label{eq:s1s2b}
\end{equation}
These two equations are biquadratic in $s_1$, $s_2$. To eliminate $s_2$ from these equations, we rewrite them as
\begin{equation}
\begin{split}
    a_1 s_2^2 + b_1s_2 + c_1 = 0, \quad a_2 s_2^2 + b_2s_2 + c_2 = 0,
\end{split}
\label{eq:equations_abc}
\end{equation}
where $a_1$, $b_1$, $c_1$, $a_2$, $b_2$, $c_2$ are univariate quadratic polynomials in $s_1$. Let $\Delta_1 = b_1^2 - 4a_1c_1$, $\Delta_2 = b_2^2 - 4a_2c_2$ be the discriminants of \eqref{eq:equations_abc}.

If equations \eqref{eq:equations_abc} have a common root in $s_2$, there holds
\begin{equation}
    \frac{-b_1 \pm \sqrt{\Delta_1}}{2a_1} = \frac{-b_2 \pm \sqrt{\Delta_2}}{2a_2}.
\end{equation}
This can be transformed into a univariate polynomial equation
\begin{equation}
    ((-b_1a_2 + b_2a_1)^2 - \Delta_1a_2^2 - \Delta_2a_1^2)^2 - 4\Delta_1\Delta_2(a_2a_1)^2
\end{equation}
which is divisible with $4a_1^2a_2^2$, leading to
\begin{equation}
\begin{split}
    4c_1^2a_2^2 - 4b_1c_1a_2b_2 + b_1^2b_2^2 + 8a_1c_1a_2c_2 \\ - 4a_1b_1b_2c_2+ 4a_1^2c_2^2 - \Delta_1\Delta_2=0. \label{eq:eq_el}
\end{split}
\end{equation}
This is a degree $8$ univariate polynomial in $s_1$, which factorizes into
\begin{equation}
    (\gamma_4s_1^4 + \gamma_3s_1^3 + \gamma_2s_1^2 + \gamma_1s_1 + \gamma_0)(\delta_2s_1^2 + \delta_1s_1 + \delta_0)^2. \label{eq:factorized}
\end{equation}
While $\gamma_0,\ldots,\gamma_4$ depend on all $\mathbf{v}_1,\ldots,\mathbf{v}_4, \mathbf{w}_1,\ldots,\mathbf{w}_4$, $\delta_0,\delta_1,\delta_2$ depend only on $\mathbf{v}_1,\mathbf{v}_2,\mathbf{w}_1,\mathbf{w}_2$. As the true solution $s_1$ depends on both views, it satisfies $(\gamma_4s_1^4 + \gamma_3s_1^3 + \gamma_2s_1^2 + \gamma_1s_1 + \gamma_0)$, while the solutions to $(\delta_2s_1^2 + \delta_1s_1 + \delta_0)$ are spurious. Therefore, the problem only has $4$ solutions.

To find $s_1$, we construct $\gamma_0,\ldots,\gamma_4$, and solve the quartic equation in the closed form. Then, we construct $s_2$ for every $s_1$ from \eqref{eq:equations_abc} as
\begin{equation}
    s_2 = \frac{a_1 c_2 - a_2 c_1}{a_2 b_1 - a_1 b_2},
\end{equation}
and recover $\alpha$, $\mathbf{R}$ from \eqref{eq:alpha_R_1}, \eqref{eq:alpha_R_2} as
\begin{equation}
    \alpha = \frac{\lVert \mathbf{v}_1 + s_1 \mathbf{w}_1 \rVert}{\lVert \mathbf{v}_3 + s_2 \mathbf{w}_3 \rVert},
\end{equation}

\begin{equation}
\begin{split}
\mathbf{R} = \left[ \begin{smallmatrix}
    \alpha(\mathbf{v}_3 + s_2 \mathbf{w}_3) \ \alpha(\mathbf{v}_4 + s_2 \mathbf{w}_4) \  \alpha^2(\mathbf{v}_3 + s_2 \mathbf{w}_3)\times(\mathbf{v}_4 + s_2 \mathbf{w}_4)
\end{smallmatrix} \right] \\
\left[ \begin{smallmatrix}
    (\mathbf{v}_1 + s_1 \mathbf{w}_1) \ (\mathbf{v}_2 + s_1 \mathbf{w}_2) \  (\mathbf{v}_1 + s_1 \mathbf{w}_1)\times(\mathbf{v}_2 + s_1 \mathbf{w}_2)
    \end{smallmatrix}  \right]^{-1}.
\end{split}
\end{equation}
Finally, we estimate the translation $\mathbf{t}$ from \eqref{eq:constraint_point}. The average runtime of the solver is 415ns on a laptop with i7-1355U.
%
%

\paragraph{Constructing the univariate coefficients} In the rest of this section, we discuss, how the equation \eqref{eq:eq_el} is factorized into \eqref{eq:factorized} and how the coefficients $\gamma_0,\ldots,\gamma_4$ are constructed.

We first tried constructing equation \eqref{eq:eq_el} symbolically using the entries of the vectors $\mathbf{v}_i,\mathbf{w}_i,i \in \{1,\ldots,4\}$ and factorize this in Macaulay2 to obtain the coefficients $\gamma_0,\ldots,\gamma_4$, but the factorization failed as the coefficients of the resulting equation were too complex. Therefore, we simplified the equation by constructing coefficients $k_1,\ldots,k_{18}$ from the vectors $\mathbf{v}_1,\ldots,\mathbf{v}_4$, $\mathbf{w}_1,\ldots,\mathbf{w}_4$ as

\begin{equation}
    \begin{split}
        k_1 &= \mathbf{v}_1^T\mathbf{v}_1, \ \
        k_2 = \mathbf{v}_2^T\mathbf{v}_2, \ \
        k_3 = \mathbf{v}_3^T\mathbf{v}_3, \\
        k_4 &= \mathbf{v}_4^T\mathbf{v}_4, \ \
        k_5 = \mathbf{w}_1^T\mathbf{w}_1,\ \
        k_6 = \mathbf{w}_2^T\mathbf{w}_2,\\
        k_7 &= \mathbf{w}_3^T\mathbf{w}_3,\ \
        k_8 = \mathbf{w}_4^T\mathbf{w}_4,\ \
        k_9 = -\mathbf{w}_3^T\mathbf{w}_4,\\
        k_{10} &= \mathbf{w}_1^T\mathbf{w}_2,\ \
        k_{11} = \mathbf{v}_1^T\mathbf{v}_2,\\
        k_{12} &= \mathbf{w}_1^T\mathbf{v}_2 + \mathbf{v}_1^T\mathbf{w}_2,\ \
        k_{13} = \mathbf{v}_2^T\mathbf{w}_2,\\
        k_{14} &= -(\mathbf{w}_3^T\mathbf{v}_4 + \mathbf{v}_3^T\mathbf{w}_4),\ \
        k_{15} = \mathbf{v}_4^T\mathbf{w}_4,\\
        k_{16} &= \mathbf{v}_3^T\mathbf{v}_4,\ \
        k_{17} = \mathbf{v}_1^T\mathbf{w}_1,\ \
        k_{18} = \mathbf{v}_3^T\mathbf{w}_3,\\ \label{eq:k}
    \end{split}
\end{equation}
We further constructed the coefficients of the polynomials $a_1, b_1, c_1, a_2, b_2, c_2$ as functions of $k_1,\ldots,k_{18}$, and then constructed equation \eqref{eq:eq_el} from these coefficients. This becomes less complex than constructing \eqref{eq:eq_el} from the original measurements or from the vectors $\mathbf{v}_1,\ldots,\mathbf{v_4},\mathbf{w}_1,\ldots,\mathbf{w}_4$, allowing us to successfully factorize it in Macaulay2~\cite{M2}.
Using this approach, we obtained a factorization in the form
\begin{equation}
    (\gamma_4s_1^4 + \gamma_3s_1^3 + \gamma_2s_1^2 + \gamma_1s_1 + \gamma_0) (k_6 s_1^2 + 2 k_{13} s_1 + k_{2})^2. \label{eq:final_polynomial}
\end{equation}
The exact form of the $\gamma$ coefficients is presented in the Supplementary. Note, that the entries $k_6, k_{12}, k_{13}$ all depend on the first view only. Therefore, we conclude that the roots of $(k_6 s_1^2 + 2 k_{13} s_1 + k_{12})$ do not come from any geometric configuration, but they are spurious artifacts of the polynomial representation.
\section{From dense matches to a refined pose}
\label{sec:method}

Our minimal solvers consume, per correspondence, a local affine frame and a monocular depth with its image gradient. Neither is produced by a
standard matcher, and neither survives a standard non-minimal fit. This section
describes the two ends of the pipeline that make the solvers usable on real
images: how an affine correspondence is obtained from a dense matcher
(\cref{sec:method_ac}), and how the final estimate is refined over all inliers
(\cref{sec:method_refine}).

Throughout this section, $\mathbf{u} = (u,v)^\top$ denotes principal-point-centred pixel
coordinates, $\mathbf{b} = (u/f, v/f, 1)^\top$ the corresponding bearing (calibrated coordinates),
$\mathbf{A} \in \mathbb{R}^{2\times2}$ the local affine map from image~1 to
image~2, and $d$ the sampled monodepth with gradient
$\mathbf{g} = (\partial d/\partial u, \partial d/\partial v)^\top$.

\subsection{Affine correspondences from a dense matcher}
\label{sec:method_ac}

An affine correspondence is a point pair together with the local linearisation
of the image-to-image map around it. Classically, it comes from an affine-covariant
detector, whose repeatability is the bottleneck. We instead read it off a dense
matcher: a modern dense method predicts a \emph{warp field}, and the affine
matrix \emph{is} the Jacobian of that field. Nothing needs to be detected.

Concretely, we use RoMa~\cite{edstedt2024roma}, which returns a warp
$\mathbf{w}$ sampled on a regular grid together with a per-pixel certainty
$c$. Writing the warp in pixels as $\mathbf{u}_2 = \mathbf{w}(\mathbf{u}_1)$, the affine frame becomes:
\begin{equation}
  \mathbf{A}(\mathbf{u}_1) \;=\;
  \frac{\partial \mathbf{w}}{\partial \mathbf{u}_1}
  \;=\;
  \begin{bmatrix}
    \partial u_2/\partial u_1 & \partial u_2/\partial v_1\\[2pt]
    \partial v_2/\partial u_1 & \partial v_2/\partial v_1
  \end{bmatrix},
  \label{eq:warp_jacobian}
\end{equation}
which we evaluate by central differences on the warp grid. Because the grid is
regular in image~1 by construction, the differencing steps
$(\Delta u_1, \Delta v_1)$ are exact and known, so Eq.~\ref{eq:warp_jacobian}
costs two subtractions per entry and no optimisation. RoMa's warp is
symmetric; only the half that is a regular grid over image~1 admits this
construction, and that is the half we differentiate.

Point correspondences are then drawn by RoMa's own certainty-weighted sampler
($10^4$ samples per pair), and each sample inherits the affine matrix of its
nearest grid node. The certainty $c$ is retained as a per-correspondence
confidence and used to order the correspondences.

Two properties of this construction are worth stating because they shape the
rest of the paper. First, it is essentially free: the Jacobian is a finite
difference of a field the matcher already computed, so an affine correspondence
costs no more than a point correspondence. Second, its noise is
\emph{structured} rather than independent -- the warp is an upsampled network
output, already smooth at the grid scale. Replacing the central differences by
a weighted least-squares affine fit over a window of grid nodes therefore
changes nothing measurable; there is no independent
noise for a larger window to average away.

Depth and its gradient are sampled at the same locations by a robust local
plane fit: over a $(2r+1)^2$ window ($r=7$) with Gaussian spatial weights and a
MAD-based mask that rejects depth discontinuities, we fit
$d \approx a\,\Delta u + b\,\Delta v + c$ and take the fitted centre value as
$d$ and $(a,b)$ as $\mathbf{g}$. Depth and gradient are thus consistent with a
single local plane, which is exactly the surface model the solvers assume.
Coordinates and gradients are finally mapped into the solver's units -- the
principal point is subtracted, non-square pixels are rectified by a per-axis
scale, and $\mathbf{A}$ and $\mathbf{g}$ are transformed by the corresponding
chain rule.

\subsection{Non-minimal refinement}
\label{sec:method_refine}

A minimal solver only selects a hypothesis; on a benchmark of this size the
final fit over all inliers decides the accuracy. The default choice -- a
point-only epipolar bundle -- optimises precisely the objective the five-point
algorithm optimises, and consequently discards every measurement that makes our
input different. We therefore refine pose \emph{and} the depth calibration
jointly, on a cost that mixes epipolar and reprojection residuals.

\vspace{2mm}\noindent\textbf{Parameterisation.}
Monocular depth is determined only up to an affine transform per image, so the
depth entering the geometry is
\begin{equation}
  D_1 = d_1 + s_1, \qquad D_2 = \alpha\, d_2 + \beta,
  \label{eq:depth_affinity}
\end{equation}
where only the \emph{pair} $(\alpha, \beta)$ is identifiable, not a scale and
an offset separately. With $D_1$ carrying no scale of its own, the translation
becomes metric in the depth units of image~1 -- a quantity epipolar geometry
cannot observe at all. The refined vector is
\begin{equation}
  \boldsymbol{\theta} =
  \bigl(\boldsymbol{\omega},\; \mathbf{t},\;
        \log f_1,\; \log f_2,\; s_1,\; \alpha,\; \beta \bigr)
  \in \mathbb{R}^{11},
\end{equation}
with the rotation updated multiplicatively,
$\mathbf{R} \leftarrow \mathbf{R}\,\exp([\boldsymbol{\omega}]_\times)$, and the
focal lengths in the log domain so they stay positive. The two focal terms are frozen.

\vspace{2mm}\noindent\textbf{Residuals.}
Each inlier contributes the epipolar Sampson error in pixels,
$r_{\mathrm{epi}}$, computed from
$\mathbf{F} = \mathbf{K}_2^{-\top}[\mathbf{t}]_\times \mathbf{R}\,
\mathbf{K}_1^{-1}$, and a symmetric pair of depth-reprojection errors as follows:
\begin{align}
  \mathbf{r}^{1\rightarrow2} &= \pi_{f_2}\!\bigl(
      \mathbf{R}\,D_1\mathbf{b}_1 + \mathbf{t}\bigr) - \mathbf{u}_2,
  \label{eq:reproj_fwd}\\
  \mathbf{r}^{2\rightarrow1} &= \pi_{f_1}\!\bigl(
      \mathbf{R}^\top(D_2\mathbf{b}_2 - \mathbf{t})\bigr) - \mathbf{u}_1,
  \label{eq:reproj_bwd}
\end{align}
where $\pi_f(\mathbf{X}) = f(X/Z, Y/Z)^\top$. Unlike the epipolar term, these
constrain the translation \emph{length} and the depth affinity, so
Eq.~\ref{eq:depth_affinity} is estimated from all inliers rather than from the
single correspondence that the minimal solver sampled. The two directions are
included symmetrically because each is blind to one image's depth calibration.
A correspondence whose corrected depth or reprojected depth falls behind either
camera is charged the full truncated cost rather than dropped, so that a step
cannot buy a lower objective by pushing points behind a camera.

\vspace{2mm}\noindent\textbf{Objective and optimisation.}
The blocks are combined as
\begin{equation}
  \min_{\boldsymbol{\theta}} \;
  \sum_{k \in \mathcal{I}} \Bigl[
    \rho\bigl(r_{\mathrm{epi},k}^2\bigr)
    + \rho\bigl(w^2\|\mathbf{r}^{1\rightarrow2}_k\|^2\bigr)
    + \rho\bigl(w^2\|\mathbf{r}^{2\rightarrow1}_k\|^2\bigr)
  \Bigr],
  \label{eq:refine_objective}
\end{equation}
with $\rho$ a truncated quadratic at the method's inlier threshold and
$w = 0.5$, i.e.\ the reprojection terms are allowed twice the pixel budget of
the epipolar one, reflecting that monocular depth error is the larger of the
two. We minimise Eq.~\eqref{eq:refine_objective} with Levenberg--Marquardt.

\section{Synthetic Experiments} \label{sec:synthetic}

\begin{figure}[t]
       \centering
       \begin{tikzpicture}

\pgfplotsset{table/search path={results}}

\pgfplotsset{
  every axis/.append style={
    width=4.8cm, height=3.5cm,
    xmin=-16, xmax=2,
    xtick={-15,-10,-5,0},
    xticklabels={$10^{-15}$,$10^{-10}$,$10^{-5}$,$10^{0}$},
    ymin=0,
    scaled y ticks = base 10:-3,
    tick label style={font=\small},
    label style={font=\small},
    title style={font=\small},
    grid=major,
    grid style={gray!20},
  },
}

\begin{groupplot}[group style={group size=2 by 1, horizontal sep=0.6cm}]

  \nextgroupplot[title={Rotation stability},
                 xlabel={$\log_{10}$ of rotation error (deg)},
                 ylabel={frequency},
                 ylabel style={yshift=-0.05in},
                 legend to name=leg:stab,
                 legend columns=5,
                 legend style={column sep=0.5ex, font=\small}]
    \addplot[blue, very thick, mark=none]
      table[x=bin, y=rot] {stability_1AC_D.dat};
    \addlegendentry{ours}
    \addplot[red, very thick, mark=none, densely dashed]
      table[x=bin, y=rot] {stability_MADPose_3pt.dat};
    \addlegendentry{\cite{yu2025madpose}}
    \addplot[black!60!green, very thick, mark=none, dash pattern=on 3pt off 2pt on 1pt off 2pt]
      table[x=bin, y=rot] {stability_RePoseD_3pt.dat};
    \addlegendentry{\cite{kocurvik2025reposed}}
    \addplot[orange!90!black, very thick, mark=none, densely dotted]
      table[x=bin, y=rot] {stability_2AC.dat};
    \addlegendentry{\cite{DBLP:journals/tip/BarathH18}}
    \addplot[magenta!80!black, very thick, mark=none, dash pattern=on 7pt off 3pt]
      table[x=bin, y=rot] {stability_5pt.dat};
    \addlegendentry{\cite{nister2004}}

  \nextgroupplot[title={Translation stability},
                 xlabel={$\log_{10}$ of translation error (deg)}]
    \addplot[blue, very thick, mark=none]
      table[x=bin, y=tra] {stability_1AC_D.dat};
    \addplot[red, very thick, mark=none, densely dashed]
      table[x=bin, y=tra] {stability_MADPose_3pt.dat};
    \addplot[black!60!green, very thick, mark=none, dash pattern=on 3pt off 2pt on 1pt off 2pt]
      table[x=bin, y=tra] {stability_RePoseD_3pt.dat};
    \addplot[orange!90!black, very thick, mark=none, densely dotted]
      table[x=bin, y=tra] {stability_2AC.dat};
    \addplot[magenta!80!black, very thick, mark=none, dash pattern=on 7pt off 3pt]
      table[x=bin, y=tra] {stability_5pt.dat};

\end{groupplot}

\node[anchor=south, yshift=2mm] at (current bounding box.north) {\ref{leg:stab}};

\end{tikzpicture}
       \caption{Numerical stability. Histogram of the $\log_{10}$ rotation (top) and translation (bottom) error in degrees, over 100 000 noiseless minimal problems.}\label{fig:stability}
\end{figure}
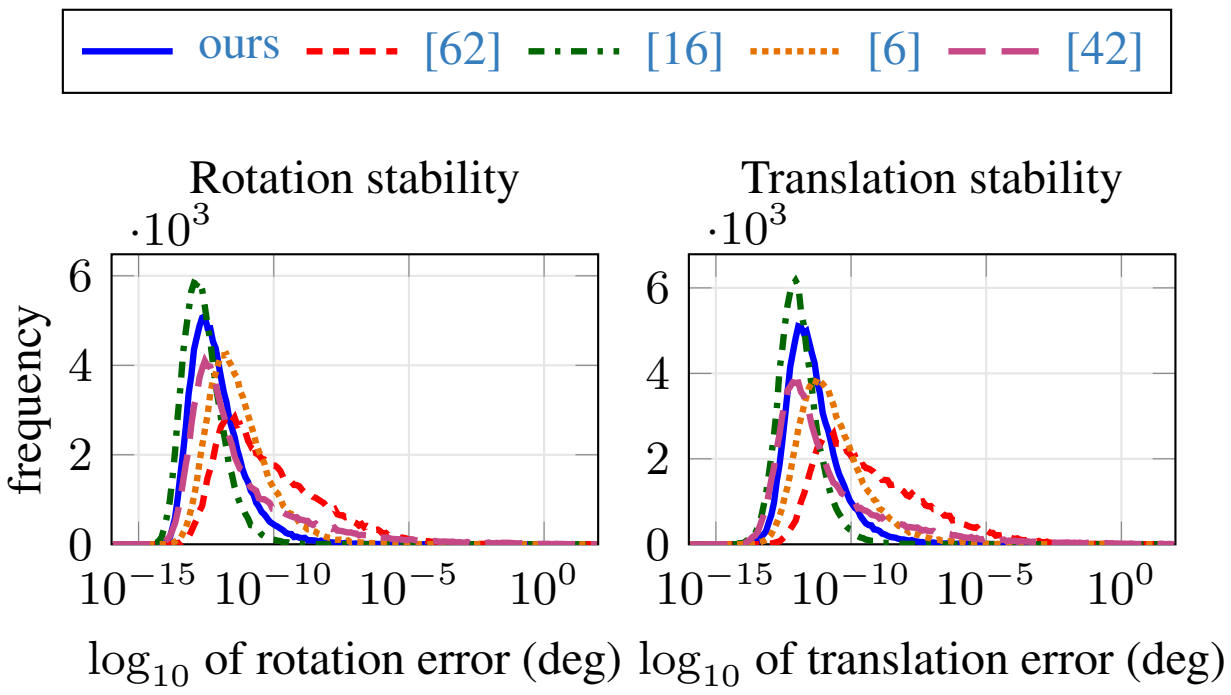


We evaluate the proposed solver on synthetic data, reporting its stability on noiseless input
and its accuracy under image, affine, depth and depth-gradient noise to isolate how
each source of input error propagates through the solver. We compare with four SotA solvers:
MADPose~\cite{yu2025madpose} and RePoseD~\cite{kocurvik2025reposed}, which take three PCs with
their depths, the two-AC essential matrix solver~\cite{DBLP:journals/tip/BarathH18}, and the
5pt solver~\cite{nister2004}. 


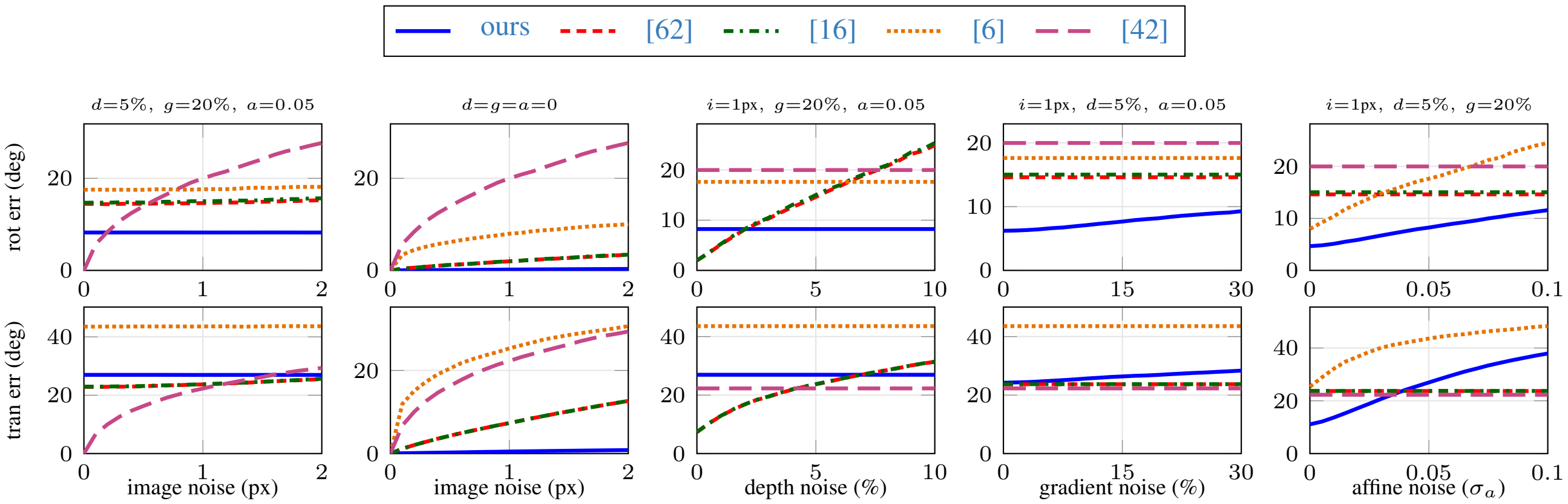
\begin{figure*}[t]
       \centering
       \begin{tikzpicture}

\pgfplotsset{table/search path={results}}

\pgfplotsset{
  every axis/.append style={
    scale only axis=true,
    width=2.6cm, height=1.6cm,
    enlarge x limits=false,
    ymin=0,
    enlarge y limits={upper, value=0.15},
    try min ticks=3,
    max space between ticks=45,
    xlabel near ticks,
    ylabel near ticks,
    title style={yshift=-0.25cm},
    xlabel style={yshift=0.25cm},
    tick label style={font=\scriptsize},
    label style={font=\scriptsize},
    title style={font=\tiny, yshift=1pt},
    grid=major,
    grid style={gray!20},
  },
}

\begin{groupplot}[group style={group size=5 by 2,
                               horizontal sep=0.75cm, vertical sep=0.40cm}]

  \nextgroupplot[xtick={0,1,2},
                 title={$d{=}5\%,\ g{=}20\%,\ a{=}0.05$},
                 ylabel={rot err (deg)},
                 legend to name=leg:noise,
                 legend columns=5,
                 legend style={column sep=1.5ex, font=\small}]
    \addplot[blue, very thick, mark=none]
      table[x=level, y=rot_1acd] {noise_r1.dat};
    \addlegendentry{ours}
    \addplot[red, very thick, mark=none, densely dashed]
      table[x=level, y=rot_mad] {noise_r1.dat};
    \addlegendentry{\cite{yu2025madpose}}
    \addplot[black!60!green, very thick, mark=none, dash pattern=on 3pt off 2pt on 1pt off 2pt]
      table[x=level, y=rot_repd] {noise_r1.dat};
    \addlegendentry{\cite{kocurvik2025reposed}}
    \addplot[orange!90!black, very thick, mark=none, densely dotted]
      table[x=level, y=rot_2ac] {noise_r1.dat};
    \addlegendentry{\cite{DBLP:journals/tip/BarathH18}}
    \addplot[magenta!80!black, very thick, mark=none, dash pattern=on 7pt off 3pt]
      table[x=level, y=rot_5pt] {noise_r1.dat};
    \addlegendentry{\cite{nister2004}}

  \nextgroupplot[xtick={0,1,2},
                 title={$d{=}g{=}a{=}0$}]
    \addplot[blue, very thick, mark=none]
      table[x=level, y=rot_1acd] {noise_r5.dat};
    \addplot[red, very thick, mark=none, densely dashed]
      table[x=level, y=rot_mad] {noise_r5.dat};
    \addplot[black!60!green, very thick, mark=none, dash pattern=on 3pt off 2pt on 1pt off 2pt]
      table[x=level, y=rot_repd] {noise_r5.dat};
    \addplot[orange!90!black, very thick, mark=none, densely dotted]
      table[x=level, y=rot_2ac] {noise_r5.dat};
    \addplot[magenta!80!black, very thick, mark=none, dash pattern=on 7pt off 3pt]
      table[x=level, y=rot_5pt] {noise_r5.dat};

  \nextgroupplot[xtick={0,5,10},
                 title={$i{=}1$px$,\ g{=}20\%,\ a{=}0.05$}]
    \addplot[blue, very thick, mark=none]
      table[x=level, y=rot_1acd] {noise_r2.dat};
    \addplot[red, very thick, mark=none, densely dashed]
      table[x=level, y=rot_mad] {noise_r2.dat};
    \addplot[black!60!green, very thick, mark=none, dash pattern=on 3pt off 2pt on 1pt off 2pt]
      table[x=level, y=rot_repd] {noise_r2.dat};
    \addplot[orange!90!black, very thick, mark=none, densely dotted]
      table[x=level, y=rot_2ac] {noise_r2.dat};
    \addplot[magenta!80!black, very thick, mark=none, dash pattern=on 7pt off 3pt]
      table[x=level, y=rot_5pt] {noise_r2.dat};

  \nextgroupplot[xtick={0,15,30},
                 title={$i{=}1$px$,\ d{=}5\%,\ a{=}0.05$}]
    \addplot[blue, very thick, mark=none]
      table[x=level, y=rot_1acd] {noise_r3.dat};
    \addplot[red, very thick, mark=none, densely dashed]
      table[x=level, y=rot_mad] {noise_r3.dat};
    \addplot[black!60!green, very thick, mark=none, dash pattern=on 3pt off 2pt on 1pt off 2pt]
      table[x=level, y=rot_repd] {noise_r3.dat};
    \addplot[orange!90!black, very thick, mark=none, densely dotted]
      table[x=level, y=rot_2ac] {noise_r3.dat};
    \addplot[magenta!80!black, very thick, mark=none, dash pattern=on 7pt off 3pt]
      table[x=level, y=rot_5pt] {noise_r3.dat};

  \nextgroupplot[xtick={0,0.05,0.1}, xticklabels={$0$,$0.05$,$0.1$},
                 title={$i{=}1$px$,\ d{=}5\%,\ g{=}20\%$}]
    \addplot[blue, very thick, mark=none]
      table[x=level, y=rot_1acd] {noise_r4.dat};
    \addplot[red, very thick, mark=none, densely dashed]
      table[x=level, y=rot_mad] {noise_r4.dat};
    \addplot[black!60!green, very thick, mark=none, dash pattern=on 3pt off 2pt on 1pt off 2pt]
      table[x=level, y=rot_repd] {noise_r4.dat};
    \addplot[orange!90!black, very thick, mark=none, densely dotted]
      table[x=level, y=rot_2ac] {noise_r4.dat};
    \addplot[magenta!80!black, very thick, mark=none, dash pattern=on 7pt off 3pt]
      table[x=level, y=rot_5pt] {noise_r4.dat};

  \nextgroupplot[xtick={0,1,2},
                 xlabel={image noise (px)},
                 ylabel={tran err (deg)}]
    \addplot[blue, very thick, mark=none]
      table[x=level, y=tra_1acd] {noise_r1.dat};
    \addplot[red, very thick, mark=none, densely dashed]
      table[x=level, y=tra_mad] {noise_r1.dat};
    \addplot[black!60!green, very thick, mark=none, dash pattern=on 3pt off 2pt on 1pt off 2pt]
      table[x=level, y=tra_repd] {noise_r1.dat};
    \addplot[orange!90!black, very thick, mark=none, densely dotted]
      table[x=level, y=tra_2ac] {noise_r1.dat};
    \addplot[magenta!80!black, very thick, mark=none, dash pattern=on 7pt off 3pt]
      table[x=level, y=tra_5pt] {noise_r1.dat};

  \nextgroupplot[xtick={0,1,2},
                 xlabel={image noise (px)}]
    \addplot[blue, very thick, mark=none]
      table[x=level, y=tra_1acd] {noise_r5.dat};
    \addplot[red, very thick, mark=none, densely dashed]
      table[x=level, y=tra_mad] {noise_r5.dat};
    \addplot[black!60!green, very thick, mark=none, dash pattern=on 3pt off 2pt on 1pt off 2pt]
      table[x=level, y=tra_repd] {noise_r5.dat};
    \addplot[orange!90!black, very thick, mark=none, densely dotted]
      table[x=level, y=tra_2ac] {noise_r5.dat};
    \addplot[magenta!80!black, very thick, mark=none, dash pattern=on 7pt off 3pt]
      table[x=level, y=tra_5pt] {noise_r5.dat};

  \nextgroupplot[xtick={0,5,10},
                 xlabel={depth noise (\%)}]
    \addplot[blue, very thick, mark=none]
      table[x=level, y=tra_1acd] {noise_r2.dat};
    \addplot[red, very thick, mark=none, densely dashed]
      table[x=level, y=tra_mad] {noise_r2.dat};
    \addplot[black!60!green, very thick, mark=none, dash pattern=on 3pt off 2pt on 1pt off 2pt]
      table[x=level, y=tra_repd] {noise_r2.dat};
    \addplot[orange!90!black, very thick, mark=none, densely dotted]
      table[x=level, y=tra_2ac] {noise_r2.dat};
    \addplot[magenta!80!black, very thick, mark=none, dash pattern=on 7pt off 3pt]
      table[x=level, y=tra_5pt] {noise_r2.dat};

  \nextgroupplot[xtick={0,15,30},
                 xlabel={gradient noise (\%)}]
    \addplot[blue, very thick, mark=none]
      table[x=level, y=tra_1acd] {noise_r3.dat};
    \addplot[red, very thick, mark=none, densely dashed]
      table[x=level, y=tra_mad] {noise_r3.dat};
    \addplot[black!60!green, very thick, mark=none, dash pattern=on 3pt off 2pt on 1pt off 2pt]
      table[x=level, y=tra_repd] {noise_r3.dat};
    \addplot[orange!90!black, very thick, mark=none, densely dotted]
      table[x=level, y=tra_2ac] {noise_r3.dat};
    \addplot[magenta!80!black, very thick, mark=none, dash pattern=on 7pt off 3pt]
      table[x=level, y=tra_5pt] {noise_r3.dat};

  \nextgroupplot[xtick={0,0.05,0.1}, xticklabels={$0$,$0.05$,$0.1$},
                 xlabel={affine noise ($\sigma_a$)}]
    \addplot[blue, very thick, mark=none]
      table[x=level, y=tra_1acd] {noise_r4.dat};
    \addplot[red, very thick, mark=none, densely dashed]
      table[x=level, y=tra_mad] {noise_r4.dat};
    \addplot[black!60!green, very thick, mark=none, dash pattern=on 3pt off 2pt on 1pt off 2pt]
      table[x=level, y=tra_repd] {noise_r4.dat};
    \addplot[orange!90!black, very thick, mark=none, densely dotted]
      table[x=level, y=tra_2ac] {noise_r4.dat};
    \addplot[magenta!80!black, very thick, mark=none, dash pattern=on 7pt off 3pt]
      table[x=level, y=tra_5pt] {noise_r4.dat};

\end{groupplot}

\node[anchor=south, yshift=2mm] at (current bounding box.north) {\ref{leg:noise}};

\end{tikzpicture}
       \caption{Robustness to noise. Rotation (rows 1 and 3) and translation (rows 2 and 4)
error in degrees, averaged over 10 000 solved instances per noise level. The top block
sweeps image noise, the bottom block affine and depth noise; the parameters held fixed in
each sweep ($i$ for image noise, $d$ for depth noise, $g$ for gradient noise, and $a$ for affine noise) are given in the title above it.}\label{fig:noise}
\end{figure*}

\noindent\textbf{Numerical Stability.}
We generate a rotation $\mathbf{R}_{gt}$ with axis $\sim U[-1,1]^3$ and angle
$\sim U[5^\circ,40^\circ]$ and a translation $\mathbf{t}_{gt} \sim U(-1,1)^3$. Both cameras have focal length $1000$px and image size $1000 \times 1000$ px.
For a PC, we sample
$\mathbf{X} \sim \mathcal{N}([0,0,5]^\top, \mathbf{I})$ and discard it if its z-depth is below $1$. For an AC, we take a plane through $\mathbf{X}$ with a random normal $\mathbf{n}$, sample three more points on it with in-plane standard deviation one, fit a homography $\mathbf{H}$ to the four PCs by the normalised DLT~\cite{hartley2004multiple}, and take $\mathbf{A}$ as its derivative at the first
PC~\cite{barath2016novel}. We discard correspondences for which the angle between the plane normal and the viewing ray exceeds $75^\circ$ in either image, since the plane approaches being parallel to the viewing ray. Planes seen close to edge-on in either image, i.e. with
$|\mathbf{n}^\top (u,v,1)^\top| < 0.3$, are also excluded, since the affine frame degenerates
there. Each scene provides five such correspondences on five planes, so that the three- and
five-point solvers see the same instances. The z-depth field
and its gradient are obtained as
$\lambda(u,v) = (\mathbf{n}^\top\mathbf{X}) / (\mathbf{n}^\top (u,v,1)^\top)$ and
$\partial\lambda/\partial u = -\lambda^2 n_1 / (\mathbf{n}^\top\mathbf{X})$. Monocular depth
is defined only up to a per-image shift and a shared scale, so we sample
$\alpha \sim U[0.6,1.6]$ and $s_1, s_2 \sim U[-0.4,0.4]$ and set $\lambda_1 - s_1$,
$\lambda_2/\alpha - s_2$, and divide the gradients in the second image by $\alpha$. We
measure the rotation error as the angle of $\mathbf{R}_{est}^\top \mathbf{R}_{gt}$ and the
translation error as the acute angle between $\mathbf{t}_{est}$ and $\mathbf{t}_{gt}$, both in
degrees. We run every solver on $n = 100000$ noiseless instances, scoring the candidate
pose that minimises the larger of the two errors. Figure~\ref{fig:stability} shows histograms
of the $\log_{10}$ errors.

\noindent\textbf{Tests with noise.}
We perturb the minimal problems generated above with artificial noise. We add zero-mean
Gaussian noise of standard deviation $i$ to each coordinate of the two projections;
$\mathbf{A}$ is evaluated at the perturbed location, so the image noise also displaces the
point at which it is anchored. We add zero-mean Gaussian noise of standard deviation
$\sigma_a$ to each of the four entries of $\mathbf{A}$. Finally, we multiply each depth by a
log-normal factor $\exp(\mathcal{N}(0, d^2))$ (the error of a monocular estimator is proportional to the depth, and
predicting a point twice too far is as likely as predicting it twice too near) and each of the four gradient components by an independent
$1 + \mathcal{N}(0, g^2)$ with its own standard deviation $g$, as the monocular estimators predict the depth and its local slope with different accuracies.

\begin{table*}[t]
  \centering
  \small
  \setlength{\tabcolsep}{4pt}
  \begin{tabular}{lccccccccc|c}
    \toprule
    & \multicolumn{3}{c}{Metric3D} & \multicolumn{3}{c}{MoGe-2} & \multicolumn{3}{c}{DAv2} & \\
    \cmidrule(lr){2-4}\cmidrule(lr){5-7}\cmidrule(lr){8-10}
    Method & @5$^\circ$ & @10$^\circ$ & @20$^\circ$ & @5$^\circ$ & @10$^\circ$ & @20$^\circ$ & @5$^\circ$ & @10$^\circ$ & @20$^\circ$ & Time [ms] \\
    \midrule
    \textbf{1AC-shift (ours)} & \underline{\textbf{34.8}} & \underline{\textbf{57.3}} & \underline{\textbf{74.0}} & 33.9 & 56.6 & 73.7 & 32.9 & 55.2 & 72.5 & 46 \\
    MADPose~\cite{yu2025madpose} & 34.7 & 57.2 & 73.9 & {34.3} & \textbf{56.9} & \textbf{73.9} & {33.5} & \textbf{56.1} & \textbf{73.2} & 246 \\
    5pt Nister~\cite{nister2004} & 33.0 & 55.2 & 72.2 & 32.9 & 55.1 & 72.2 & 33.0 & 55.3 & 72.4 & \textbf{18} \\
    RePoseD~\cite{kocurvik2025reposed} & 34.7 & 56.8 & 73.5 & \textbf{34.7} & 56.7 & 73.4 & \textbf{33.9} & 55.9 & 72.9 & 140 \\
     2AC essential~\cite{DBLP:journals/tip/BarathH18} & 32.8 & 54.4 & 71.0 & 32.5 & 54.3 & 71.4 & 32.5 & 54.2 & 71.0 & 37 \\
    \bottomrule
  \end{tabular}
  \caption{\textbf{ScanNet-1500.} Pose AUC (\%) at $5^\circ/10^\circ/20^\circ$ for every monocular depth estimator. Correspondences and ground truth are identical across methods; each method uses its own tuned inlier threshold. Best results for each metric are in bold. The best result across all depth predictors is underlined.}
  \label{tab:scannet}
\end{table*}

\begin{table*}[t]
  \centering
  \small
  \setlength{\tabcolsep}{4pt}
  \begin{tabular}{lccccccccc|c}
    \toprule
    & \multicolumn{3}{c}{Metric3D} & \multicolumn{3}{c}{MoGe-2} & \multicolumn{3}{c}{DAv2} & \\
    \cmidrule(lr){2-4}\cmidrule(lr){5-7}\cmidrule(lr){8-10}
    Method & @5$^\circ$ & @10$^\circ$ & @20$^\circ$ & @5$^\circ$ & @10$^\circ$ & @20$^\circ$ & @5$^\circ$ & @10$^\circ$ & @20$^\circ$ & Time [ms] \\
    \midrule
    \textbf{1AC-shift (ours)} & \textbf{82.9} & \textbf{89.9} & \textbf{94.4} & \underline{\textbf{83.2}} & \underline{\textbf{90.2}} & \underline{\textbf{94.6}} & \textbf{82.8} & \textbf{90.0} & \textbf{94.5} & \textbf{15} \\
    MADPose~\cite{yu2025madpose} & 69.5 & 81.8 & 90.0 & 77.8 & 87.6 & 93.4 & 64.3 & 78.4 & 88.3 & 319 \\
    RePoseD~\cite{kocurvik2025reposed} & 78.5 & 87.5 & 93.2 & 81.7 & 89.5 & 94.3 & 72.9 & 83.8 & 91.1 & 290 \\
    5pt Nister~\cite{nister2004} & 80.6 & 88.7 & 93.8 & 80.6 & 88.7 & 93.8 & 80.7 & 88.8 & 93.9 & 20 \\
    2AC essential~\cite{DBLP:journals/tip/BarathH18} & 78.8 & 85.6 & 90.1 & 78.5 & 85.4 & 89.8 & 79.5 & 86.4 & 90.9 & 30 \\
    \bottomrule
  \end{tabular}
  \caption{\textbf{PhotoTourism-9900.} Pose AUC (\%) at $5^\circ/10^\circ/20^\circ$ for every monocular depth estimator. Correspondences and ground truth are identical across methods; each method uses its own tuned inlier threshold. The best result across all depth predictors is underlined.}
  \label{tab:phototourism}
\end{table*}

\noindent\textbf{Noise Levels.}
We consider $i \in [0,2]$ px at $f = 1000$ px. For the affine noise we use the range
of~\cite{Barath2026RollingShutter}, which calibrates it against real detectors, reporting a
median AC residual of $\sigma_a \approx 0.05$ for AffNet~\cite{mishkin2018affnet} and
$\approx 0.10$ for RoMa~\cite{edstedt2024roma}; we take $\sigma_a \in [0, 0.1]$. After a scale and shift alignment, SotA monocular depth estimators report an
accuracy of $4.72\,\%$ for MoGe~\cite{wang2025moge}, $7.37\,\%$ for
DAv2~\cite{yang2024depthanything} and $9.43\,\%$ for UniDepth~\cite{piccinelli2024unidepth};
we take $d \in [0, 10]\,\%$. The error of the depth \emph{gradient} is not measured directly
in recent papers, but the surface normal it encodes is: monocular normal estimators report a
median angular error of $5.5$--$7^\circ$~\cite{hu2024metric3dv2}, corresponding to a relative
gradient error of about $20$--$25\,\%$; we take $g \in [0, 30]\,\%$. Parameters that are not
varied are fixed at $i = 1$ px, $\sigma_a = 0.05$, $d = 5\,\%$ and $g = 20\,\%$. We
additionally vary the image noise with the other three switched off, to isolate its effect.
Every level is averaged over $10000$ instances on which the solver returns at least one
solution; all solvers receive the same instances, and all levels are seeded to differ only in
the perturbation applied to the same problems. The results are reported in
Figure~\ref{fig:noise}.

\noindent\textbf{Results.}
On noiseless input all five solvers are numerically stable: every histogram in
Figure~\ref{fig:stability} is unimodal with its mode between $10^{-13}$ and $10^{-10}$
degrees, and none has a second peak at large errors. Our solver peaks near $10^{-12}$
degrees in both and exceeds $0.1^\circ$ on one sample in $10^{5}$.

Under noise, each solver is sensitive to the input it consumes. Ours is insensitive to the
depth values, since the pose depends only on the depth gradient, and most sensitive to the
affine error: over $\sigma_a \in [0, 0.1]$ its mean rotation error grows from $4.7^\circ$ to
$11.6^\circ$, the gradient over $[0, 30]\,\%$ moves it from $6.2^\circ$ to $9.3^\circ$, and
image noise over $[0,2]$ px has a marginal influence. MADPose and RePoseD are most sensitive
to the depth, 2AC to $\mathbf{A}$, and the five-point algorithm to the image noise.

At the fixed operating point the mean rotation errors rank $8.2^\circ$ (ours), $14.6^\circ$
(MADPose), $15.0^\circ$ (RePoseD), $17.6^\circ$ (2AC) and $20.0^\circ$ (five-point), and the
translation errors $22.3^\circ$ (five-point), $23.7^\circ$ (MADPose and RePoseD),
$26.9^\circ$ (ours) and $43.6^\circ$ (2AC). These averages are conditional on a solution being
returned, which happens on $64\,\%$ of the samples for ours, $55\,\%$ for MADPose and RePoseD,
$79\,\%$ for 2AC and $98\,\%$ for the five-point algorithm. 
The solvers report failure if all solutions to the system are complex.
All numbers in this section come
from a single minimal sample, without RANSAC, local optimisation or non-linear refinement; the
pose errors of the complete pipeline in Section~\ref{sec:experiments} are accordingly lower, providing robustness to the noise and to the solver failures.

\begin{table*}[t]
  \centering
  \small
  \setlength{\tabcolsep}{5pt}
  \begin{tabular}{lcccccc|c}
    \toprule
    & \multicolumn{3}{c}{KITTI-00} & \multicolumn{3}{c}{EuRoC MH\_01} & \\
    \cmidrule(lr){2-4}\cmidrule(lr){5-7}
    Frame stride & 5 & 10 & 20 & 5 & 10 & 20 & Time [ms] \\
    \midrule
    \textbf{1AC-shift (ours)} & \textbf{83.5} & \textbf{83.2} & {76.8} & \textbf{61.7} & \textbf{65.0} & \textbf{66.7} & \textbf{14} \\
    MADPose~\cite{yu2025madpose} & 82.9 & 82.7 & 75.0 & 48.8 & 53.8 & 59.0 & 259 \\
    RePoseD~\cite{kocurvik2025reposed} & \textbf{83.5} & 83.1 & \textbf{77.1} & 59.2 & 62.8 & 64.3 & 202 \\
    5pt Nister~\cite{nister2004} & \textbf{83.5} & \textbf{83.2} & 73.2 & 61.1 & 64.4 & 66.1 & 18 \\
    2AC essential~\cite{DBLP:journals/tip/BarathH18} & \textbf{83.5} & 83.0 & 74.0 & \textbf{61.7} & 64.9 & 66.3 & 33 \\
    \bottomrule
  \end{tabular}
  \caption{\textbf{Sequence data at three baseline lengths.} Pose AUC@5$^\circ$ (\%) with MoGe-2 depth on one KITTI odometry sequence and one EuRoC MAV sequence; the frame stride sweeps the baseline with everything else fixed.
  }
  \label{tab:sequences}
\end{table*}

\section{Real-World Experiments}
\label{sec:experiments}

\subsection{Experimental setup}

\vspace{2mm}\noindent\textbf{Datasets.}
We evaluate on three datasets that between them cover the two regimes our
solvers target.
\textbf{ScanNet-1500}~\cite{dai2017scannet} ($1500$ pairs with ground-truth
poses and intrinsics) is the standard indoor benchmark: short baselines, large
viewpoint changes and texture-poor surfaces.
\textbf{PhotoTourism}~\cite{jin2021image} consists of unstructured internet
photographs. We use the $9900$ pairs of the validation split (\emph{sacre\_coeur} and
\emph{st\_peters\_square}, $4950$ each).
Finally, to sweep the baseline length with everything else held fixed, we add
one sequence from \textbf{KITTI} odometry~\cite{geiger2012kitti} (sequence
$00$, forward vehicle motion) and one from \textbf{EuRoC MAV}~\cite{burri2016euroc}
(\emph{MH\_01}, hand-held indoor flight), evaluating pairs of frames $5$, $10$
and $20$ apart. EuRoC's lens distortion
($k_1 = -0.28$) cannot be represented by the pinhole model our solvers assume,
so its frames are undistorted once and the depth network is run on the
undistorted images, keeping depth and geometry in the same camera.

\vspace{2mm}\noindent\textbf{Monocular depth.}
To separate what the solvers do from what a particular network does, experiments are repeated with three depth estimators:
\textbf{Metric3D}~\cite{yin2023metric3d},
\textbf{MoGe-2}~\cite{wang2025moge2} and
\textbf{Depth Anything V2}~\cite{yang2024depthanything} (metric heads, indoor
or outdoor as appropriate). All three predict the $z$ coordinate of the scene
point in the camera frame, which is exactly the quantity our formulation
assumes. MoGe-2 additionally predicts a metric point map, so its depth carries
no offset. Depth maps are computed once per image and cached.

\vspace{2mm}\noindent\textbf{Correspondences.}
Affine correspondences come from the dense warp of
RoMa~\cite{edstedt2024roma}: the local $2\times2$ affine matrix is the
Jacobian of the warp, evaluated by central differences on the warp grid, and
the points are drawn by RoMa's certainty-weighted sampler. At each keypoint
the depth and its image gradients are estimated by a robust local plane fit
over a $15\times15$ window with a MAD test that rejects pixels straddling
depth discontinuities. Every method receives the same $2000$ correspondences
per pair.

\vspace{2mm}\noindent\textbf{Baselines and protocol.}
We compare against the
\textbf{5-point} algorithm~\cite{nister2004} (SupeRANSAC~\cite{barath2025superansac}
implementation) and \textbf{MADPose}~\cite{yu2025madpose}, the state of the
art in relative pose from monocular depth, which jointly estimates the pose
and a per-image affine depth correction.
Our solvers are integrated into
SupeRANSAC as minimal solvers of sample size one
and scored by the pixel Sampson error. 
Depth enters hypothesis generation and
the final refinement, but never the scoring, so the comparison against
point-based baselines is exact. Each method is evaluated at its own inlier
threshold, and tuned on a disjoint $400$-pair subset. 5pt and 2AC solvers receive point-based refinement, while the other solvers receive the depth-aware refinement \eqref{eq:refine_objective}. Evaluation of 5pt and 2AC with depth-aware refinement is in SM.
Runtimes are single-threaded on one CPU core, and exclude matching, monodepth and depth sampling. These take (on RTX 4090 in ms): RoMa per pair: 360 on ScanNet, 339 on PhotoTourism, 1403 on ETH3D; Metric3D v2/MoGe-2/DAv2, per image: (240/79/98) on ScanNet and PhotoTourism, (466/519/681) on ETH3D; depth sampling: 90. 

\vspace{2mm}\noindent\textbf{Metrics.}
We report the AUC of the pose-error curve at $5^\circ$, $10^\circ$ and
$20^\circ$, where the pose error is the maximum of the rotation and
translation angular errors.

\noindent The same tables at AUC@$10^\circ$ and AUC@$20^\circ$ are given in
each table below;
the conclusions do not depend on the threshold: the ordering of the methods
changes in only $3$ of the $8$ dataset--depth combinations, and in
each case between methods separated by at most $0.5$ AUC@$5^\circ$ points.

\subsection{Experimental results}
\label{sec:exp_calibrated}

Tables~\ref{tab:scannet},\ref{tab:phototourism} report one table per dataset, each covering every monocular depth estimator at AUC@$5^\circ$, $10^\circ$ and $20^\circ$. Our
single-correspondence solver is the most accurate method on ScanNet with
Metric3D depth ($34.8$ vs.\ $34.7$ for MADPose) and on all PhotoTourism
columns ($82.9$ and $82.6$, ahead of the 5-point algorithm by $1.1$ and $0.5$
and of MADPose by $5.7$ and $19.1$). On the remaining combinations, it is
within $0.1$--$0.8$ points of the best method. It reaches that accuracy from a
\emph{single} correspondence per hypothesis and at $15$--$46$\,ms per pair,
against $246$--$316$\,ms for MADPose and $140$--$290$ for RePoseD -- a factor of roughly $3$ to $20$. Further experimental evaluation is in the SM.

\vspace{2mm}\noindent\textbf{Robustness to the depth estimator.}
Reading each table across depth models isolates how much each
method leans on the depth network, and this is where the formulations differ
most. On PhotoTourism, where the two networks genuinely disagree, our AUC@5
changes by $0.3$ points between MoGe-2 and Depth Anything V2 while MADPose
loses $13.7$; on ScanNet the spread across all three networks is $0.7$ for our
method and $1.2$ for MADPose. The reason is structural: a single affine
correspondence constrains the pose through \emph{local depth ratios and
gradients}, whereas methods that fit a global scale and offset per image
inherit the global behaviour of the network. 

%

\subsection{Baseline length and motion direction}
\label{sec:exp_sequences}

Table~\ref{tab:sequences} sweeps the frame stride on one KITTI and one EuRoC
sequence. The two behave oppositely, and the reason is the direction of the
motion rather than the size of the baseline: on EuRoC every method
\emph{improves} as the frames separate ($61.7 \to 66.6$ for our solver),
because the sideways flight makes a longer baseline better conditioned, while
on KITTI accuracy falls ($83.5 \to 75.9$) as the forward motion reduces the
overlap between the views.
Our solver beats MADPose on both sequences, by $0.5$--$0.9$ points on
KITTI and by $7.6$--$12.9$ on EuRoC.

\section{Conclusion}
\label{sec:conclusion}

We have developed \oursolver, a new minimal solver that recovers the calibrated relative pose
of two cameras together with the scale and the shift of a monocular depth map, from a single
affine correspondence. This matches modern depth estimators, which predict the $z$
coordinate of a scene point rather than its distance from the camera centre, and often
determine it only up to a per-image scale and shift. The solver is closed-form: it reduces the
problem to a single quartic polynomial, returns four solutions, and runs in $415$\,ns.

We have compared \oursolver with the state-of-the-art~\cite{yu2025madpose,kocurvik2025reposed,DBLP:journals/tip/BarathH18} and the five-point algorithm~\cite{nister2004} on
synthetic data and on ScanNet~\cite{dai2017scannet}, PhotoTourism~\cite{jin2021image},
KITTI~\cite{geiger2012kitti} and EuRoC~\cite{burri2016euroc}, using three monocular depth
estimators. It matched or outperformed the state of the art on every dataset while running
three to twenty times faster than the other depth-based solvers. The code is at \url{github.com/petrhruby97/1AC-shift}.

\section*{Acknowledgements}
The project was started during the ICERM topical workshop on Mathematics of 3D Reconstruction.

{
    \small
    \bibliographystyle{ieeenat_fullname}
    \bibliography{main}

@String(IJCV = {Int. J. Comput. Vis.})

@String(CVPR= {IEEE Conf. Comput. Vis. Pattern Recog.})

@String(ICCV= {Int. Conf. Comput. Vis.})

@String(ECCV= {Eur. Conf. Comput. Vis.})

@String(ICPR = {Int. Conf. Pattern Recog.})

@String(BMVC= {Brit. Mach. Vis. Conf.})

@String(TIP  = {IEEE Trans. Image Process.})

@String(IJCV  = {IJCV})

@String(CVPR  = {CVPR})

@String(ICCV  = {ICCV})

@String(ECCV  = {ECCV})

@String(ICPR  = {ICPR})

@String(BMVC  =	{BMVC})

@String(TIP   = {IEEE TIP})

@inproceedings{dai2017scannet,
  title={{ScanNet}: Richly-annotated {3D} reconstructions of indoor scenes},
  author={Dai, Angela and Chang, Angel X and Savva, Manolis and Halber, Maciej and Funkhouser, Thomas and Nie{\ss}ner, Matthias},
  booktitle={CVPR}, year={2017}}

@article{jin2021image,
  title={Image matching across wide baselines: From paper to practice},
  author={Jin, Yuhe and Mishkin, Dmytro and Mishchuk, Anastasiia and Matas, Ji{\v{r}}{\'\i} and Fua, Pascal and Yi, Kwang Moo and Trulls, Eduard},
  journal={IJCV}, volume={129}, number={2}, pages={517--547}, year={2021}}

@inproceedings{yin2023metric3d,
  title={Metric{3D}: Towards zero-shot metric {3D} prediction from a single image},
  author={Yin, Wei and Zhang, Chi and Chen, Hao and Cai, Zhipeng and Yu, Gang and Wang, Kaixuan and Chen, Xiaozhi and Shen, Chunhua},
  booktitle={ICCV}, year={2023}}

@article{hu2024metric3dv2,
  title={{Metric3D v2}: A versatile monocular geometric foundation model for zero-shot metric depth and surface normal estimation},
  author={Hu, Mu and Yin, Wei and Zhang, Chi and Cai, Zhipeng and Long, Xiaoxiao and Chen, Hao and Wang, Kaixuan and Yu, Gang and Shen, Chunhua and Shen, Shaojie},
  journal={IEEE TPAMI}, volume={46}, number={12}, pages={10579--10596}, year={2024}}

@inproceedings{wang2025moge2,
  title={{MoGe-2}: Accurate monocular geometry with metric scale and sharp details},
  author={Wang, Ruicheng and Xu, Sicheng and Dong, Yue and Deng, Yu and Xiang, Jianfeng and Lv, Zelong and Sun, Guangzhong and Tong, Xin and Yang, Jiaolong},
  booktitle={NeurIPS}, year={2025}}

@inproceedings{yang2024depthanything,
  title={Depth Anything {V2}},
  author={Yang, Lihe and Kang, Bingyi and Huang, Zilong and Zhao, Zhen and Xu, Xiaogang and Feng, Jiashi and Zhao, Hengshuang},
  booktitle={NeurIPS}, year={2024}}

@inproceedings{edstedt2024roma,
  title={{RoMa}: Robust dense feature matching},
  author={Edstedt, Johan and Sun, Qiyu and Bokman, Georg and Wadenb{\"a}ck, M{\aa}rten and Felsberg, Michael},
  booktitle={CVPR}, year={2024}}

@article{nister2004,
  title={An efficient solution to the five-point relative pose problem},
  author={Nist{\'e}r, David},
  journal={TPAMI}, volume={26}, number={6}, pages={756--770}, year={2004}}

@inproceedings{yu2025madpose,
  title={Relative pose estimation through affine corrections of monocular depth priors},
  author={Yu, Yifan and Liu, Shaohui and Pautrat, R{\'e}mi and Pollefeys, Marc and Larsson, Viktor},
  booktitle={CVPR}, year={2025}}

@article{barath2025superansac,
  title={{SupeRANSAC}: One {RANSAC} to rule them all},
  author={Barath, Daniel},
  journal={arXiv preprint}, year={2025}}

@inproceedings{geiger2012kitti,
  title={Are we ready for autonomous driving? The {KITTI} vision benchmark suite},
  author={Geiger, Andreas and Lenz, Philip and Urtasun, Raquel},
  booktitle={CVPR}, year={2012}}

@article{burri2016euroc,
  title={The {EuRoC} micro aerial vehicle datasets},
  author={Burri, Michael and Nikolic, Janosch and Gohl, Pascal and Schneider, Thomas and Rehder, Joern and Omari, Sammy and Achtelik, Markus W and Siegwart, Roland},
  journal={IJRR}, volume={35}, number={10}, pages={1157--1163}, year={2016}}

@inproceedings{schonberger2016colmap,
  title={Structure-from-motion revisited},
  author={Sch{\"o}nberger, Johannes L and Frahm, Jan-Michael},
  booktitle={CVPR}, year={2016}}

@article{ranftl2022midas,
  title={Towards robust monocular depth estimation: Mixing datasets for zero-shot cross-dataset transfer},
  author={Ranftl, Ren{\'e} and Lasinger, Katrin and Hafner, David and Schindler, Konrad and Koltun, Vladlen},
  journal={TPAMI}, volume={44}, number={3}, pages={1623--1637}, year={2022}}

@inproceedings{ranftl2021dpt,
  title={Vision transformers for dense prediction},
  author={Ranftl, Ren{\'e} and Bochkovskiy, Alexey and Koltun, Vladlen},
  booktitle={ICCV}, year={2021}}

@inproceedings{yang2024depthanythingv1,
  title={Depth Anything: Unleashing the power of large-scale unlabeled data},
  author={Yang, Lihe and Kang, Bingyi and Huang, Zilong and Xu, Xiaogang and Feng, Jiashi and Zhao, Hengshuang},
  booktitle={CVPR}, year={2024}}

@inproceedings{ke2024marigold,
  title={Repurposing diffusion-based image generators for monocular depth estimation},
  author={Ke, Bingxin and Obukhov, Anton and Huang, Shengyu and Metzger, Nando and Daudt, Rodrigo Caye and Schindler, Konrad},
  booktitle={CVPR}, year={2024}}

@inproceedings{fu2024geowizard,
  title={{GeoWizard}: Unleashing the diffusion priors for {3D} geometry estimation from a single image},
  author={Fu, Xiao and Yin, Wei and Hu, Mu and Wang, Kaixuan and Ma, Yuexin and Tan, Ping and Shen, Shaojie and Lin, Dahua and Long, Xiaoxiao},
  booktitle={ECCV}, year={2024}}

@inproceedings{yin2021leres,
  title={Learning to recover {3D} scene shape from a single image},
  author={Yin, Wei and Zhang, Jianming and Wang, Oliver and Niklaus, Simon and Mai, Long and Chen, Simon and Shen, Chunhua},
  booktitle={CVPR}, year={2021}}

@inproceedings{wang2025moge,
  title={{MoGe}: Unlocking accurate monocular geometry estimation for open-domain images with optimal training supervision},
  author={Wang, Ruicheng and Xu, Sicheng and Dai, Cassie and Xiang, Jianfeng and Deng, Yu and Tong, Xin and Yang, Jiaolong},
  booktitle={CVPR}, year={2025}}

@Misc{M2,
      author = {Grayson, Daniel R. and Stillman, Michael E.},
      title = {Macaulay2, a software system for research in algebraic geometry},
      howpublished = {Available at \url{http://www2.macaulay2.com}}
}

@inproceedings{DBLP:conf/eccv/HrubyPB24,
  title={Semicalibrated relative pose from an affine correspondence and monodepth},
  author={Hruby, Petr and Pollefeys, Marc and Barath, Daniel},
  booktitle={ECCV}, year={2024}}

@inproceedings{DBLP:conf/icpr/PerdochMC06,
  title={Epipolar geometry from two correspondences},
  author={Perdoch, Michal and Matas, Jiri and Chum, Ondrej},
  booktitle={ICPR}, year={2006}}

@inproceedings{chum2003epipolar,
  title={Epipolar geometry from three correspondences},
  author={Chum, Ondrej and Matas, Jiri and Obdrzalek, Stepan},
  booktitle={Computer Vision Winter Workshop}, year={2003}}

@inproceedings{DBLP:conf/visapp/BarathMH15,
  title={Novel methods for estimating surface normals from affine transformations},
  author={Barath, Daniel and Moln{\'a}r, J{\'o}zsef and Hajder, Levente},
  booktitle={VISAPP}, year={2015}}

@article{DBLP:journals/cviu/BentolilaF14,
  title={Conic epipolar constraints from affine correspondences},
  author={Bentolila, Jacob and Francos, Joseph M.},
  journal={CVIU}, year={2014}}

@inproceedings{DBLP:conf/cvpr/Raposo016,
  title={Theory and practice of structure-from-motion using affine correspondences},
  author={Raposo, Carolina and Barreto, Jo{\~a}o P.},
  booktitle={CVPR}, year={2016}}

@article{DBLP:journals/tip/BarathH18,
  title={Efficient recovery of essential matrix from two affine correspondences},
  author={Barath, Daniel and Hajder, Levente},
  journal={TIP}, year={2018}}

@inproceedings{DBLP:conf/eccv/EichhardtC18,
  title={Affine correspondences between central cameras for rapid relative pose estimation},
  author={Eichhardt, Ivan and Chetverikov, Dmitry},
  booktitle={ECCV}, year={2018}}

@inproceedings{Barath2026RollingShutter,
  author    = {Daniel Barath},
  title     = {Rolling Shutter Relative Pose Estimation Made Practical},
  booktitle = {European Conference on Computer Vision (ECCV)},
  year      = {2026}
}

@inproceedings{DBLP:conf/eccv/EichhardtB20,
  title={Relative pose from deep learned depth and a single affine correspondence},
  author={Eichhardt, Ivan and Barath, Daniel},
  booktitle={ECCV}, year={2020}}

@inproceedings{eigen2014depth,
  title={Depth map prediction from a single image using a multi-scale deep network},
  author={Eigen, David and Puhrsch, Christian and Fergus, Rob},
  booktitle={NeurIPS}, year={2014}}

@inproceedings{eigen2015predicting,
  title={Predicting depth, surface normals and semantic labels with a common multi-scale convolutional architecture},
  author={Eigen, David and Fergus, Rob},
  booktitle={ICCV}, year={2015}}

@inproceedings{saxena2005learning,
  title={Learning depth from single monocular images},
  author={Saxena, Ashutosh and Chung, Sung H. and Ng, Andrew Y.},
  booktitle={NeurIPS}, year={2005}}

@article{saxena2008depth,
  title={{3-D} depth reconstruction from a single still image},
  author={Saxena, Ashutosh and Chung, Sung H. and Ng, Andrew Y.},
  journal={IJCV}, volume={76}, number={1}, pages={53--69}, year={2008}}

@article{saxena2009make3d,
  title={{Make3D}: Learning {3D} scene structure from a single still image},
  author={Saxena, Ashutosh and Sun, Min and Ng, Andrew Y.},
  journal={TPAMI}, volume={31}, number={5}, pages={824--840}, year={2009}}

@article{agarwal2011rome,
  title={Building {Rome} in a day},
  author={Agarwal, Sameer and Furukawa, Yasutaka and Snavely, Noah and Simon, Ian and Curless, Brian and Seitz, Steven M. and Szeliski, Richard},
  journal={Commun. ACM}, volume={54}, number={10}, pages={105--112}, year={2011}}

@inproceedings{heinly2015reconstructing,
  title={Reconstructing the world* in six days *(as captured by the {Yahoo} 100 million image dataset)},
  author={Heinly, Jared and Sch{\"o}nberger, Johannes L. and Dunn, Enrique and Frahm, Jan-Michael},
  booktitle={CVPR}, year={2015}}

@article{murartal2015orbslam,
  title={{ORB-SLAM}: A versatile and accurate monocular {SLAM} system},
  author={Mur-Artal, Ra{\'u}l and Montiel, Jos{\'e} M. M. and Tard{\'o}s, Juan D.},
  journal={IEEE Trans. Robotics}, volume={31}, number={5}, pages={1147--1163}, year={2015}}

@article{campos2021orbslam3,
  title={{ORB-SLAM3}: An accurate open-source library for visual, visual-inertial, and multimap {SLAM}},
  author={Campos, Carlos and Elvira, Richard and G{\'o}mez Rodr{\'i}guez, Juan J. and Montiel, Jos{\'e} M. M. and Tard{\'o}s, Juan D.},
  journal={IEEE Trans. Robotics}, volume={37}, number={6}, pages={1874--1890}, year={2021}}

@inproceedings{engel2014lsdslam,
  title={{LSD-SLAM}: Large-scale direct monocular {SLAM}},
  author={Engel, Jakob and Sch{\"o}ps, Thomas and Cremers, Daniel},
  booktitle={ECCV}, year={2014}}

@inproceedings{sarlin2019hloc,
  title={From coarse to fine: Robust hierarchical localization at large scale},
  author={Sarlin, Paul-Edouard and Cadena, Cesar and Siegwart, Roland and Dymczyk, Marcin},
  booktitle={CVPR}, year={2019}}

@article{lynen2020largescale,
  title={Large-scale, real-time visual-inertial localization revisited},
  author={Lynen, Simon and Zeisl, Bernhard and Aiger, Dror and Bosse, Michael and Hesch, Joel and Pollefeys, Marc and Siegwart, Roland and Sattler, Torsten},
  journal={IJRR}, volume={39}, number={9}, year={2020}}

@inproceedings{panek2022meshloc,
  title={{MeshLoc}: Mesh-based visual localization},
  author={Panek, Vojtech and Kukelova, Zuzana and Sattler, Torsten},
  booktitle={ECCV}, year={2022}}

@inproceedings{nister2004visual,
  title={Visual odometry},
  author={Nist{\'e}r, David and Naroditsky, Oleg and Bergen, James},
  booktitle={CVPR}, year={2004}}

@article{nister2006visual,
  title={Visual odometry for ground vehicle applications},
  author={Nist{\'e}r, David and Naroditsky, Oleg and Bergen, James},
  journal={J. Field Robotics}, volume={23}, number={1}, pages={3--20}, year={2006}}

@article{furukawa2015tutorial,
  title={Multi-view stereo: A tutorial},
  author={Furukawa, Yasutaka and Hern{\'a}ndez, Carlos},
  journal={Found. Trends Comput. Graph. Vis.}, volume={9}, number={1-2}, pages={1--148}, year={2015}}

@inproceedings{furukawa2010internetscale,
  title={Towards {Internet}-scale multi-view stereo},
  author={Furukawa, Yasutaka and Curless, Brian and Seitz, Steven M. and Szeliski, Richard},
  booktitle={CVPR}, year={2010}}

@article{fischler1981ransac,
  title={Random sample consensus: A paradigm for model fitting with applications to image analysis and automated cartography},
  author={Fischler, Martin A. and Bolles, Robert C.},
  journal={Commun. ACM}, volume={24}, number={6}, pages={381--395}, year={1981}}

@book{hartley2004multiple,
  title={Multiple View Geometry in Computer Vision},
  author={Hartley, Richard and Zisserman, Andrew},
  edition={2}, publisher={Cambridge University Press}, year={2004}}

@article{lowe2004sift,
  title={Distinctive image features from scale-invariant keypoints},
  author={Lowe, David G.},
  journal={IJCV}, volume={60}, number={2}, pages={91--110}, year={2004}}

@inproceedings{mishkin2018affnet,
  title={Repeatability is not enough: Learning affine regions via discriminability},
  author={Mishkin, Dmytro and Radenovic, Filip and Matas, Jiri},
  booktitle={ECCV}, year={2018}}

@inproceedings{barath2016novel,
  title={Novel ways to estimate homography from local affine transformations},
  author={Barath, Daniel and Hajder, Levente},
  booktitle={VISAPP}, year={2016}}

@inproceedings{barath2022sift,
  title={Relative pose from {SIFT} features},
  author={Barath, Daniel and Kukelova, Zuzana},
  booktitle={ECCV}, year={2022}}

@inproceedings{liwicki2017scale,
  title={Scale exploiting minimal solvers for relative pose with calibrated cameras},
  author={Liwicki, Stephan and Zach, Christopher},
  booktitle={BMVC}, year={2017}}

@inproceedings{hajder2020planar,
  title={Relative planar motion for vehicle-mounted cameras from a single affine correspondence},
  author={Hajder, Levente and Barath, Daniel},
  booktitle={ICRA}, year={2020}}

@inproceedings{guan2020minimal,
  title={Minimal solutions for relative pose with a single affine correspondence},
  author={Guan, Banglei and Zhao, Ji and Li, Zhang and Sun, Fang and Fraundorfer, Friedrich},
  booktitle={CVPR}, year={2020}}

@inproceedings{astermark2024fast,
  title={Fast relative pose estimation using relative depth},
  author={Astermark, Jonathan and Ding, Yaqing and Larsson, Viktor and Heyden, Anders},
  booktitle={3DV}, year={2024}}

@inproceedings{barath2022depth,
  title={Relative pose solvers using monocular depth},
  author={Barath, Daniel and Sweeney, Chris},
  booktitle={ICPR}, year={2022}}

@inproceedings{ding2025fundamental,
  title={Fundamental matrix estimation using relative depths},
  author={Ding, Yaqing and V{\'a}vra, V{\'a}clav and Bhayani, Snehal and Wu, Qianliang and Yang, Jian and Kukelova, Zuzana},
  booktitle={ECCV}, year={2024}}

@inproceedings{kocurvik2025reposed,
  title={{RePoseD}: Efficient relative pose estimation with known depth information},
  author={Ding, Yaqing and Kocur, Viktor and V{\'a}vra, V{\'a}clav and Berger Halad{\'o}v{\'a}, Zuzana and Yang, Jian and Sattler, Torsten and Kukelova, Zuzana},
  booktitle={ICCV}, year={2025}}

@inproceedings{piccinelli2024unidepth,
  title={{UniDepth}: Universal monocular metric depth estimation},
  author={Piccinelli, Luigi and Yang, Yung-Hsu and Sakaridis, Christos and Segu, Mattia and Li, Siyuan and Van Gool, Luc and Yu, Fisher},
  booktitle={CVPR}, year={2024}}
}

\clearpage
\setcounter{page}{1}
\maketitlesupplementary
\appendix
\raggedbottom

\section{Coefficients of the quartic polynomial}
\label{sec:coefficients}
Here, we give the coefficients $\gamma_0, \gamma_1, \gamma_2, \gamma_3, \gamma_4$ of the polynomial equation \eqref{eq:final_polynomial} introduced in Sec.~\ref{sec:minimal}, as a function of the coefficients $k_1,\ldots,k_{18}$ that are defined in \eqref{eq:k}.

\scriptsize

\begin{equation}
\begin{split}
\gamma_{4} = k_{3} k_{3} k_{9} k_{9} - 2 k_{3} k_{4} k_{9} k_{9} + k_{4} k_{4} k_{9} k_{9} \\
+ k_{3} k_{7} k_{14} k_{14} - k_{4} k_{7} k_{14} k_{14} - k_{3} k_{8} k_{14} k_{14} \\
+ k_{4} k_{8} k_{14} k_{14} + 2 k_{3} k_{9} k_{14} k_{15} - 2 k_{4} k_{9} k_{14} k_{15} \\
+ 2 k_{3} k_{7} k_{9} k_{16} - 2 k_{4} k_{7} k_{9} k_{16} - 2 k_{3} k_{8} k_{9} k_{16} \\
+ 2 k_{4} k_{8} k_{9} k_{16} - 2 k_{7} k_{14} k_{15} k_{16} + 2 k_{8} k_{14} k_{15} k_{16} \\
- 4 k_{9} k_{15} k_{15} k_{16} + k_{7} k_{7} k_{16} k_{16} - 2 k_{7} k_{8} k_{16} k_{16} \\
+ k_{8} k_{8} k_{16} k_{16} - 2 k_{3} k_{9} k_{14} k_{18} + 2 k_{4} k_{9} k_{14} k_{18} \\
+ 2 k_{7} k_{14} k_{16} k_{18} - 2 k_{8} k_{14} k_{16} k_{18} + 8 k_{9} k_{15} k_{16} k_{18} \\
- 4 k_{9} k_{16} k_{18} k_{18}
\end{split}
\end{equation}

\begin{equation}
\begin{split}
\gamma_{3} =  - 2 k_{3} k_{4} k_{7} k_{9} k_{12} + 2 k_{4} k_{4} k_{7} k_{9} k_{12} \\
+ 2 k_{3} k_{3} k_{8} k_{9} k_{12} - 2 k_{3} k_{4} k_{8} k_{9} k_{12} + 4 k_{3} k_{3} k_{9} k_{9} k_{13} \\
- 4 k_{3} k_{4} k_{9} k_{9} k_{13} + 4 k_{3} k_{7} k_{13} k_{14} k_{14} - 2 k_{4} k_{7} k_{13} k_{14} k_{14} \\
- 2 k_{3} k_{8} k_{13} k_{14} k_{14} + 4 k_{3} k_{7} k_{12} k_{14} k_{15} - 2 k_{4} k_{7} k_{12} k_{14} k_{15} \\
- 2 k_{3} k_{8} k_{12} k_{14} k_{15} + 4 k_{3} k_{9} k_{13} k_{14} k_{15} + 4 k_{3} k_{9} k_{12} k_{15} k_{15} \\
- 2 k_{4} k_{7} k_{7} k_{12} k_{16} + 2 k_{3} k_{7} k_{8} k_{12} k_{16} + 2 k_{4} k_{7} k_{8} k_{12} k_{16} \\
- 2 k_{3} k_{8} k_{8} k_{12} k_{16} + 8 k_{3} k_{7} k_{9} k_{13} k_{16} - 4 k_{4} k_{7} k_{9} k_{13} k_{16} \\
- 4 k_{3} k_{8} k_{9} k_{13} k_{16} - 4 k_{7} k_{13} k_{14} k_{15} k_{16} - 4 k_{7} k_{12} k_{15} k_{15} k_{16} \\
+ 4 k_{7} k_{7} k_{13} k_{16} k_{16} - 4 k_{7} k_{8} k_{13} k_{16} k_{16} - 4 k_{3} k_{4} k_{9} k_{9} k_{17} \\
+ 4 k_{4} k_{4} k_{9} k_{9} k_{17} - 2 k_{4} k_{7} k_{14} k_{14} k_{17} - 2 k_{3} k_{8} k_{14} k_{14} k_{17} \\
+ 4 k_{4} k_{8} k_{14} k_{14} k_{17} + 4 k_{3} k_{9} k_{14} k_{15} k_{17} - 8 k_{4} k_{9} k_{14} k_{15} k_{17} \\
- 4 k_{4} k_{7} k_{9} k_{16} k_{17} - 4 k_{3} k_{8} k_{9} k_{16} k_{17} + 8 k_{4} k_{8} k_{9} k_{16} k_{17} \\
- 4 k_{7} k_{14} k_{15} k_{16} k_{17} + 8 k_{8} k_{14} k_{15} k_{16} k_{17} - 16 k_{9} k_{15} k_{15} k_{16} k_{17} \\
- 4 k_{7} k_{8} k_{16} k_{16} k_{17} + 4 k_{8} k_{8} k_{16} k_{16} k_{17} - 2 k_{4} k_{7} k_{12} k_{14} k_{18} \\
- 2 k_{3} k_{8} k_{12} k_{14} k_{18} + 4 k_{4} k_{8} k_{12} k_{14} k_{18} - 8 k_{3} k_{9} k_{13} k_{14} k_{18} \\
+ 4 k_{4} k_{9} k_{13} k_{14} k_{18} - 4 k_{3} k_{9} k_{12} k_{15} k_{18} - 4 k_{4} k_{9} k_{12} k_{15} k_{18} \\
+ 8 k_{7} k_{13} k_{14} k_{16} k_{18} - 4 k_{8} k_{13} k_{14} k_{16} k_{18} + 4 k_{7} k_{12} k_{15} k_{16} k_{18} \\
+ 4 k_{8} k_{12} k_{15} k_{16} k_{18} + 16 k_{9} k_{13} k_{15} k_{16} k_{18} + 4 k_{4} k_{9} k_{14} k_{17} k_{18} \\
- 4 k_{8} k_{14} k_{16} k_{17} k_{18} + 16 k_{9} k_{15} k_{16} k_{17} k_{18} + 4 k_{4} k_{9} k_{12} k_{18} k_{18} \\
- 4 k_{8} k_{12} k_{16} k_{18} k_{18} - 16 k_{9} k_{13} k_{16} k_{18} k_{18}
\end{split}
\end{equation}

\begin{equation}
\begin{split}
\gamma_{2} = k_{4} k_{4} k_{7} k_{7} k_{12} k_{12} - 2 k_{3} k_{4} k_{7} k_{8} k_{12} k_{12} + k_{3} k_{3} k_{8} k_{8} k_{12} k_{12} \\
- 4 k_{3} k_{4} k_{7} k_{9} k_{12} k_{13} + 4 k_{3} k_{3} k_{8} k_{9} k_{12} k_{13} + 4 k_{3} k_{3} k_{9} k_{9} k_{13} k_{13} \\
+ 4 k_{3} k_{7} k_{13} k_{13} k_{14} k_{14} + 8 k_{3} k_{7} k_{12} k_{13} k_{14} k_{15} + 4 k_{3} k_{7} k_{12} k_{12} k_{15} k_{15} \\
- 4 k_{4} k_{7} k_{7} k_{12} k_{13} k_{16} + 4 k_{3} k_{7} k_{8} k_{12} k_{13} k_{16} + 8 k_{3} k_{7} k_{9} k_{13} k_{13} k_{16} \\
+ 4 k_{7} k_{7} k_{13} k_{13} k_{16} k_{16} + 4 k_{4} k_{4} k_{7} k_{9} k_{12} k_{17} - 4 k_{3} k_{4} k_{8} k_{9} k_{12} k_{17} \\
- 8 k_{3} k_{4} k_{9} k_{9} k_{13} k_{17} - 4 k_{4} k_{7} k_{13} k_{14} k_{14} k_{17} - 4 k_{3} k_{8} k_{13} k_{14} k_{14} k_{17} \\
- 4 k_{4} k_{7} k_{12} k_{14} k_{15} k_{17} - 4 k_{3} k_{8} k_{12} k_{14} k_{15} k_{17} + 8 k_{3} k_{9} k_{13} k_{14} k_{15} k_{17} \\
+ 8 k_{3} k_{9} k_{12} k_{15} k_{15} k_{17} + 4 k_{4} k_{7} k_{8} k_{12} k_{16} k_{17} - 4 k_{3} k_{8} k_{8} k_{12} k_{16} k_{17} \\
- 8 k_{4} k_{7} k_{9} k_{13} k_{16} k_{17} - 8 k_{3} k_{8} k_{9} k_{13} k_{16} k_{17} - 8 k_{7} k_{13} k_{14} k_{15} k_{16} k_{17} \\
- 8 k_{7} k_{12} k_{15} k_{15} k_{16} k_{17} - 8 k_{7} k_{8} k_{13} k_{16} k_{16} k_{17} + 4 k_{4} k_{4} k_{9} k_{9} k_{17} k_{17} \\
+ 4 k_{4} k_{8} k_{14} k_{14} k_{17} k_{17} - 8 k_{4} k_{9} k_{14} k_{15} k_{17} k_{17} + 8 k_{4} k_{8} k_{9} k_{16} k_{17} k_{17} \\
+ 8 k_{8} k_{14} k_{15} k_{16} k_{17} k_{17} - 16 k_{9} k_{15} k_{15} k_{16} k_{17} k_{17} + 4 k_{8} k_{8} k_{16} k_{16} k_{17} k_{17} \\
- 4 k_{4} k_{7} k_{12} k_{13} k_{14} k_{18} - 4 k_{3} k_{8} k_{12} k_{13} k_{14} k_{18} - 8 k_{3} k_{9} k_{13} k_{13} k_{14} k_{18} \\
- 4 k_{4} k_{7} k_{12} k_{12} k_{15} k_{18} - 4 k_{3} k_{8} k_{12} k_{12} k_{15} k_{18} - 8 k_{3} k_{9} k_{12} k_{13} k_{15} k_{18} \\
+ 8 k_{7} k_{13} k_{13} k_{14} k_{16} k_{18} + 8 k_{7} k_{12} k_{13} k_{15} k_{16} k_{18} + 8 k_{4} k_{8} k_{12} k_{14} k_{17} k_{18} \\
+ 8 k_{4} k_{9} k_{13} k_{14} k_{17} k_{18} - 8 k_{4} k_{9} k_{12} k_{15} k_{17} k_{18} - 8 k_{8} k_{13} k_{14} k_{16} k_{17} k_{18} \\
+ 8 k_{8} k_{12} k_{15} k_{16} k_{17} k_{18} + 32 k_{9} k_{13} k_{15} k_{16} k_{17} k_{18} + 4 k_{4} k_{8} k_{12} k_{12} k_{18} k_{18} \\
+ 8 k_{4} k_{9} k_{12} k_{13} k_{18} k_{18} - 8 k_{8} k_{12} k_{13} k_{16} k_{18} k_{18} - 16 k_{9} k_{13} k_{13} k_{16} k_{18} k_{18} \\
+ 2 k_{2} k_{3} k_{3} k_{9} k_{9} - 2 k_{1} k_{3} k_{4} k_{9} k_{9} - 2 k_{2} k_{3} k_{4} k_{9} k_{9} \\
+ 2 k_{1} k_{4} k_{4} k_{9} k_{9} - 2 k_{3} k_{4} k_{7} k_{9} k_{11} + 2 k_{4} k_{4} k_{7} k_{9} k_{11} \\
+ 2 k_{3} k_{3} k_{8} k_{9} k_{11} - 2 k_{3} k_{4} k_{8} k_{9} k_{11} + 2 k_{2} k_{3} k_{7} k_{14} k_{14} \\
- k_{1} k_{4} k_{7} k_{14} k_{14} - k_{2} k_{4} k_{7} k_{14} k_{14} - k_{1} k_{3} k_{8} k_{14} k_{14} \\
- k_{2} k_{3} k_{8} k_{14} k_{14} + 2 k_{1} k_{4} k_{8} k_{14} k_{14} + 2 k_{1} k_{3} k_{9} k_{14} k_{15} \\
+ 2 k_{2} k_{3} k_{9} k_{14} k_{15} - 4 k_{1} k_{4} k_{9} k_{14} k_{15} + 4 k_{3} k_{7} k_{11} k_{14} k_{15} \\
- 2 k_{4} k_{7} k_{11} k_{14} k_{15} - 2 k_{3} k_{8} k_{11} k_{14} k_{15} + 4 k_{3} k_{9} k_{11} k_{15} k_{15} \\
+ 4 k_{2} k_{3} k_{7} k_{9} k_{16} - 2 k_{1} k_{4} k_{7} k_{9} k_{16} - 2 k_{2} k_{4} k_{7} k_{9} k_{16} \\
- 2 k_{1} k_{3} k_{8} k_{9} k_{16} - 2 k_{2} k_{3} k_{8} k_{9} k_{16} + 4 k_{1} k_{4} k_{8} k_{9} k_{16} \\
- 2 k_{4} k_{7} k_{7} k_{11} k_{16} + 2 k_{3} k_{7} k_{8} k_{11} k_{16} + 2 k_{4} k_{7} k_{8} k_{11} k_{16} \\
- 2 k_{3} k_{8} k_{8} k_{11} k_{16} - 2 k_{1} k_{7} k_{14} k_{15} k_{16} - 2 k_{2} k_{7} k_{14} k_{15} k_{16} \\
+ 4 k_{1} k_{8} k_{14} k_{15} k_{16} - 8 k_{1} k_{9} k_{15} k_{15} k_{16} - 4 k_{7} k_{11} k_{15} k_{15} k_{16} \\
+ 2 k_{2} k_{7} k_{7} k_{16} k_{16} - 2 k_{1} k_{7} k_{8} k_{16} k_{16} - 2 k_{2} k_{7} k_{8} k_{16} k_{16} \\
+ 2 k_{1} k_{8} k_{8} k_{16} k_{16} - 4 k_{2} k_{3} k_{9} k_{14} k_{18} + 2 k_{1} k_{4} k_{9} k_{14} k_{18} \\
+ 2 k_{2} k_{4} k_{9} k_{14} k_{18} - 2 k_{4} k_{7} k_{11} k_{14} k_{18} - 2 k_{3} k_{8} k_{11} k_{14} k_{18} \\
+ 4 k_{4} k_{8} k_{11} k_{14} k_{18} - 4 k_{3} k_{9} k_{11} k_{15} k_{18} - 4 k_{4} k_{9} k_{11} k_{15} k_{18} \\
+ 4 k_{2} k_{7} k_{14} k_{16} k_{18} - 2 k_{1} k_{8} k_{14} k_{16} k_{18} - 2 k_{2} k_{8} k_{14} k_{16} k_{18} \\
+ 8 k_{1} k_{9} k_{15} k_{16} k_{18} + 8 k_{2} k_{9} k_{15} k_{16} k_{18} + 4 k_{7} k_{11} k_{15} k_{16} k_{18} \\
+ 4 k_{8} k_{11} k_{15} k_{16} k_{18} + 4 k_{4} k_{9} k_{11} k_{18} k_{18} - 8 k_{2} k_{9} k_{16} k_{18} k_{18} \\
- 4 k_{8} k_{11} k_{16} k_{18} k_{18}
\end{split}
\end{equation}

\begin{equation}
\begin{split}
\gamma_{1} =  - 2 k_{2} k_{3} k_{4} k_{7} k_{9} k_{12} + 2 k_{1} k_{4} k_{4} k_{7} k_{9} k_{12} \\
+ 2 k_{2} k_{3} k_{3} k_{8} k_{9} k_{12} - 2 k_{1} k_{3} k_{4} k_{8} k_{9} k_{12} + 2 k_{4} k_{4} k_{7} k_{7} k_{11} k_{12} \\
- 4 k_{3} k_{4} k_{7} k_{8} k_{11} k_{12} + 2 k_{3} k_{3} k_{8} k_{8} k_{11} k_{12} + 4 k_{2} k_{3} k_{3} k_{9} k_{9} k_{13} \\
- 4 k_{1} k_{3} k_{4} k_{9} k_{9} k_{13} - 4 k_{3} k_{4} k_{7} k_{9} k_{11} k_{13} + 4 k_{3} k_{3} k_{8} k_{9} k_{11} k_{13} \\
+ 4 k_{2} k_{3} k_{7} k_{13} k_{14} k_{14} - 2 k_{1} k_{4} k_{7} k_{13} k_{14} k_{14} - 2 k_{1} k_{3} k_{8} k_{13} k_{14} k_{14} \\
+ 4 k_{2} k_{3} k_{7} k_{12} k_{14} k_{15} - 2 k_{1} k_{4} k_{7} k_{12} k_{14} k_{15} - 2 k_{1} k_{3} k_{8} k_{12} k_{14} k_{15} \\
+ 4 k_{1} k_{3} k_{9} k_{13} k_{14} k_{15} + 8 k_{3} k_{7} k_{11} k_{13} k_{14} k_{15} + 4 k_{1} k_{3} k_{9} k_{12} k_{15} k_{15} \\
+ 8 k_{3} k_{7} k_{11} k_{12} k_{15} k_{15} - 2 k_{2} k_{4} k_{7} k_{7} k_{12} k_{16} + 2 k_{2} k_{3} k_{7} k_{8} k_{12} k_{16} \\
+ 2 k_{1} k_{4} k_{7} k_{8} k_{12} k_{16} - 2 k_{1} k_{3} k_{8} k_{8} k_{12} k_{16} + 8 k_{2} k_{3} k_{7} k_{9} k_{13} k_{16} \\
- 4 k_{1} k_{4} k_{7} k_{9} k_{13} k_{16} - 4 k_{1} k_{3} k_{8} k_{9} k_{13} k_{16} - 4 k_{4} k_{7} k_{7} k_{11} k_{13} k_{16} \\
+ 4 k_{3} k_{7} k_{8} k_{11} k_{13} k_{16} - 4 k_{1} k_{7} k_{13} k_{14} k_{15} k_{16} - 4 k_{1} k_{7} k_{12} k_{15} k_{15} k_{16} \\
+ 4 k_{2} k_{7} k_{7} k_{13} k_{16} k_{16} - 4 k_{1} k_{7} k_{8} k_{13} k_{16} k_{16} - 4 k_{2} k_{3} k_{4} k_{9} k_{9} k_{17} \\
+ 4 k_{1} k_{4} k_{4} k_{9} k_{9} k_{17} + 4 k_{4} k_{4} k_{7} k_{9} k_{11} k_{17} - 4 k_{3} k_{4} k_{8} k_{9} k_{11} k_{17} \\
- 2 k_{2} k_{4} k_{7} k_{14} k_{14} k_{17} - 2 k_{2} k_{3} k_{8} k_{14} k_{14} k_{17} + 4 k_{1} k_{4} k_{8} k_{14} k_{14} k_{17} \\
+ 4 k_{2} k_{3} k_{9} k_{14} k_{15} k_{17} - 8 k_{1} k_{4} k_{9} k_{14} k_{15} k_{17} - 4 k_{4} k_{7} k_{11} k_{14} k_{15} k_{17} \\
- 4 k_{3} k_{8} k_{11} k_{14} k_{15} k_{17} + 8 k_{3} k_{9} k_{11} k_{15} k_{15} k_{17} - 4 k_{2} k_{4} k_{7} k_{9} k_{16} k_{17} \\
- 4 k_{2} k_{3} k_{8} k_{9} k_{16} k_{17} + 8 k_{1} k_{4} k_{8} k_{9} k_{16} k_{17} + 4 k_{4} k_{7} k_{8} k_{11} k_{16} k_{17} \\
- 4 k_{3} k_{8} k_{8} k_{11} k_{16} k_{17} - 4 k_{2} k_{7} k_{14} k_{15} k_{16} k_{17} + 8 k_{1} k_{8} k_{14} k_{15} k_{16} k_{17} \\
- 16 k_{1} k_{9} k_{15} k_{15} k_{16} k_{17} - 8 k_{7} k_{11} k_{15} k_{15} k_{16} k_{17} - 4 k_{2} k_{7} k_{8} k_{16} k_{16} k_{17} \\
+ 4 k_{1} k_{8} k_{8} k_{16} k_{16} k_{17} - 2 k_{2} k_{4} k_{7} k_{12} k_{14} k_{18} - 2 k_{2} k_{3} k_{8} k_{12} k_{14} k_{18} \\
+ 4 k_{1} k_{4} k_{8} k_{12} k_{14} k_{18} - 8 k_{2} k_{3} k_{9} k_{13} k_{14} k_{18} + 4 k_{1} k_{4} k_{9} k_{13} k_{14} k_{18} \\
- 4 k_{4} k_{7} k_{11} k_{13} k_{14} k_{18} - 4 k_{3} k_{8} k_{11} k_{13} k_{14} k_{18} - 4 k_{2} k_{3} k_{9} k_{12} k_{15} k_{18} \\
- 4 k_{1} k_{4} k_{9} k_{12} k_{15} k_{18} - 8 k_{4} k_{7} k_{11} k_{12} k_{15} k_{18} - 8 k_{3} k_{8} k_{11} k_{12} k_{15} k_{18} \\
- 8 k_{3} k_{9} k_{11} k_{13} k_{15} k_{18} + 8 k_{2} k_{7} k_{13} k_{14} k_{16} k_{18} - 4 k_{1} k_{8} k_{13} k_{14} k_{16} k_{18} \\
+ 4 k_{2} k_{7} k_{12} k_{15} k_{16} k_{18} + 4 k_{1} k_{8} k_{12} k_{15} k_{16} k_{18} + 16 k_{1} k_{9} k_{13} k_{15} k_{16} k_{18} \\
+ 8 k_{7} k_{11} k_{13} k_{15} k_{16} k_{18} + 4 k_{2} k_{4} k_{9} k_{14} k_{17} k_{18} + 8 k_{4} k_{8} k_{11} k_{14} k_{17} k_{18} \\
- 8 k_{4} k_{9} k_{11} k_{15} k_{17} k_{18} - 4 k_{2} k_{8} k_{14} k_{16} k_{17} k_{18} + 16 k_{2} k_{9} k_{15} k_{16} k_{17} k_{18} \\
+ 8 k_{8} k_{11} k_{15} k_{16} k_{17} k_{18} + 4 k_{2} k_{4} k_{9} k_{12} k_{18} k_{18} + 8 k_{4} k_{8} k_{11} k_{12} k_{18} k_{18} \\
+ 8 k_{4} k_{9} k_{11} k_{13} k_{18} k_{18} - 4 k_{2} k_{8} k_{12} k_{16} k_{18} k_{18} - 16 k_{2} k_{9} k_{13} k_{16} k_{18} k_{18} \\
- 8 k_{8} k_{11} k_{13} k_{16} k_{18} k_{18}
\end{split}
\end{equation}

\begin{equation}
\begin{split}
\gamma_{0} = k_{2} k_{2} k_{3} k_{3} k_{9} k_{9} - 2 k_{1} k_{2} k_{3} k_{4} k_{9} k_{9} + k_{1} k_{1} k_{4} k_{4} k_{9} k_{9} \\
- 2 k_{2} k_{3} k_{4} k_{7} k_{9} k_{11} + 2 k_{1} k_{4} k_{4} k_{7} k_{9} k_{11} + 2 k_{2} k_{3} k_{3} k_{8} k_{9} k_{11} \\
- 2 k_{1} k_{3} k_{4} k_{8} k_{9} k_{11} + k_{4} k_{4} k_{7} k_{7} k_{11} k_{11} - 2 k_{3} k_{4} k_{7} k_{8} k_{11} k_{11} \\
+ k_{3} k_{3} k_{8} k_{8} k_{11} k_{11} + k_{2} k_{2} k_{3} k_{7} k_{14} k_{14} - k_{1} k_{2} k_{4} k_{7} k_{14} k_{14} \\
- k_{1} k_{2} k_{3} k_{8} k_{14} k_{14} + k_{1} k_{1} k_{4} k_{8} k_{14} k_{14} + 2 k_{1} k_{2} k_{3} k_{9} k_{14} k_{15} \\
- 2 k_{1} k_{1} k_{4} k_{9} k_{14} k_{15} + 4 k_{2} k_{3} k_{7} k_{11} k_{14} k_{15} - 2 k_{1} k_{4} k_{7} k_{11} k_{14} k_{15} \\
- 2 k_{1} k_{3} k_{8} k_{11} k_{14} k_{15} + 4 k_{1} k_{3} k_{9} k_{11} k_{15} k_{15} + 4 k_{3} k_{7} k_{11} k_{11} k_{15} k_{15} \\
+ 2 k_{2} k_{2} k_{3} k_{7} k_{9} k_{16} - 2 k_{1} k_{2} k_{4} k_{7} k_{9} k_{16} - 2 k_{1} k_{2} k_{3} k_{8} k_{9} k_{16} \\
+ 2 k_{1} k_{1} k_{4} k_{8} k_{9} k_{16} - 2 k_{2} k_{4} k_{7} k_{7} k_{11} k_{16} + 2 k_{2} k_{3} k_{7} k_{8} k_{11} k_{16} \\
+ 2 k_{1} k_{4} k_{7} k_{8} k_{11} k_{16} - 2 k_{1} k_{3} k_{8} k_{8} k_{11} k_{16} - 2 k_{1} k_{2} k_{7} k_{14} k_{15} k_{16} \\
+ 2 k_{1} k_{1} k_{8} k_{14} k_{15} k_{16} - 4 k_{1} k_{1} k_{9} k_{15} k_{15} k_{16} - 4 k_{1} k_{7} k_{11} k_{15} k_{15} k_{16} \\
+ k_{2} k_{2} k_{7} k_{7} k_{16} k_{16} - 2 k_{1} k_{2} k_{7} k_{8} k_{16} k_{16} + k_{1} k_{1} k_{8} k_{8} k_{16} k_{16} \\
- 2 k_{2} k_{2} k_{3} k_{9} k_{14} k_{18} + 2 k_{1} k_{2} k_{4} k_{9} k_{14} k_{18} - 2 k_{2} k_{4} k_{7} k_{11} k_{14} k_{18} \\
- 2 k_{2} k_{3} k_{8} k_{11} k_{14} k_{18} + 4 k_{1} k_{4} k_{8} k_{11} k_{14} k_{18} - 4 k_{2} k_{3} k_{9} k_{11} k_{15} k_{18} \\
- 4 k_{1} k_{4} k_{9} k_{11} k_{15} k_{18} - 4 k_{4} k_{7} k_{11} k_{11} k_{15} k_{18} - 4 k_{3} k_{8} k_{11} k_{11} k_{15} k_{18} \\
+ 2 k_{2} k_{2} k_{7} k_{14} k_{16} k_{18} - 2 k_{1} k_{2} k_{8} k_{14} k_{16} k_{18} + 8 k_{1} k_{2} k_{9} k_{15} k_{16} k_{18} \\
+ 4 k_{2} k_{7} k_{11} k_{15} k_{16} k_{18} + 4 k_{1} k_{8} k_{11} k_{15} k_{16} k_{18} + 4 k_{2} k_{4} k_{9} k_{11} k_{18} k_{18} \\
+ 4 k_{4} k_{8} k_{11} k_{11} k_{18} k_{18} - 4 k_{2} k_{2} k_{9} k_{16} k_{18} k_{18} - 4 k_{2} k_{8} k_{11} k_{16} k_{18} k_{18}
\end{split}
\end{equation}

%
%

\normalsize
\section{Additional experiments}

Here, we provide an additional experimental evaluation of the solver presented in the main paper. The correspondences, monocular depths, and RANSAC settings including the thresholds are identical to the experiments in \Cref{sec:experiments}.

We compare our solver with methods that are not mentioned in the main paper. These are on one hand the five point solver~\cite{nister2004} and the 2AC solver~\cite{DBLP:journals/tip/BarathH18} with depth-aware refinement, and on the other hand, solvers presented in \cite{DBLP:conf/eccv/EichhardtB20, DBLP:conf/eccv/HrubyPB24} that estimate the relative pose from a single affine correspondence and monocular depth, same as our method. However, unlike our method, \cite{DBLP:conf/eccv/EichhardtB20, DBLP:conf/eccv/HrubyPB24} assume that the shift is known. While \cite{DBLP:conf/eccv/EichhardtB20} assumes calibrated cameras, \cite{DBLP:conf/eccv/HrubyPB24} estimates the focal lengths alongside the pose. The runtime and accuracy of all these methods is presented in \Cref{tab:1833_ScanNet} for the Scannet dataset, in \Cref{tab:1833_PT} for PhotoTourism, and in \Cref{tab:1833_ETH} for ETH3D.

The results show that adding depth-aware refinement improves the 5 point solver~\cite{nister2004} to match our solver on ScanNet within 0.3 AUC@5$^\circ$, but lowers its performance on PhotoTourism (-3.0/-0.1/-6.3) and on ETH3D (-1.9/-1.4). 5pt with depth-aware refinement is 8-18 ms slower than ours with depth-aware refinement across all datasets. Our solver outperforms 2AC~\cite{DBLP:journals/tip/BarathH18} even with the depth-aware refinement, in terms of both accuracy and runtime. 

We can further see that \cite{DBLP:conf/eccv/EichhardtB20} ties solver on ScanNet and on ETH with MoGe-2 but ours outperforms \cite{DBLP:conf/eccv/EichhardtB20} on PhotoTourism (+0.6 to +2.5; +1.7 to +8.6 with depth-aware refinement) and on ETH3D with DAv2 (+0.4; +3.2 with depth-aware refinement). \cite{DBLP:conf/eccv/EichhardtB20} is on average 1-4 ms faster. The method \cite{DBLP:conf/eccv/HrubyPB24}, assuming unknown focal lengths, performs worse than ours in all settings (-1.0 to -10.4) and is 1.9-3.6x slower.

\begin{table}[]
    \centering
    \begin{tabular}{c|c c c|c}
        \toprule
         Method & Metric3D & MoGe-2 & DAv2 & $\tau$ (ms) \\
         \midrule
         ours & 33.5 & 33.2 & 33.1  & 17 \\
         ours + dr. & \underline{\textbf{34.8}} & 33.9 & 32.9 & 34 \\
         \midrule
\cite{DBLP:conf/eccv/EichhardtB20} & 33.5 & 33.4 & 33.0  & 13 \\
\cite{DBLP:conf/eccv/EichhardtB20} + dr. & 34.7 & \textbf{34.1} & 33.0  & 31 \\
\cite{DBLP:conf/eccv/HrubyPB24} & 22.2 & 22.1 & 19.7 & 84 \\
        \midrule
        5pt & 33.0 & 32.9 & 33.0 & 17 \\
        5pt + dr & 34.5 & 34.0 & \textbf{33.2} & 45 \\
        2AC + dr & 33.5 & 33.1 & 31.4 & 57 \\
        \bottomrule
    \end{tabular}
    \caption{\textbf{Comparison on ScanNet-1500.} Pose AUC (\%) at $5^\circ$ for every monocular depth estimator. Correspondences and ground truth are identical across methods; each method uses its own tuned inlier threshold. "+dr" means with depth-aware refinement, rows without "+dr" do not use it. $\tau$ is runtime. Best results for each depth predictor are in bold. The best result across all predictors is underlined.}
    \label{tab:1833_ScanNet}
\end{table}

\begin{table}[]
    \centering
    \begin{tabular}{c|c c c|c}
        \toprule
         Method & Metric3D & MoGe-2 & DAv2 & $\tau$ (ms) \\
         \midrule
         ours & \textbf{82.9} & 83.0 & \textbf{82.8} & 12 \\
         ours + dr. & 81.5 & \underline{\textbf{83.2}} & 81.2 & 43 \\
         \midrule
\cite{DBLP:conf/eccv/EichhardtB20} & 80.9 & 82.4 & 80.3 & 11 \\
\cite{DBLP:conf/eccv/EichhardtB20} + dr. & 74.9 & 81.5 & 72.6 & 43 \\
\cite{DBLP:conf/eccv/HrubyPB24} & 19.1 & 42.9 & 18.0 & 160 \\
        \midrule
        5pt & 80.6 & 80.6 & 80.7 & 19 \\
        5pt + dr & 77.6 & 80.5 & 74.4 & 61 \\
        2AC + dr & 73.2 & 75.6 & 72.2 & 65 \\
        \bottomrule
    \end{tabular}
    \caption{\textbf{Comparison on PhotoTourism-9900.} Pose AUC (\%) at $5^\circ$ for every monocular depth estimator. Correspondences and ground truth are identical across methods; each method uses its own tuned inlier threshold. "+dr" means with depth-aware refinement, rows without "+dr" do not use it. $\tau$ is runtime. Best results for each depth predictor are in bold. The best result across all predictors is underlined.}
    \label{tab:1833_PT}
\end{table}

\begin{table}[]
    \centering
    \begin{tabular}{c|c c|c}
        \toprule
         Method & MoGe-2 & DAv2 & $\tau$ (ms) \\
         \midrule
         ours & \underline{\textbf{95.2}} & \textbf{95.1} & 10 \\
         ours + dr. & 92.9 & 91.7 & 36 \\
\cite{DBLP:conf/eccv/EichhardtB20} & \underline{\textbf{95.2}} & 94.7 & 9 \\

\cite{DBLP:conf/eccv/EichhardtB20} + dr. & 92.6 & 88.5 & 34 \\
\cite{DBLP:conf/eccv/HrubyPB24} & 56.1 & 40.6 & 162 \\
        \midrule
        ours + dr & 92.9 & 91.7 & 36 \\
        \cite{nister2004} & 95.5 & 95.5 & 12 \\
        \cite{nister2004} + dr & 93.6 & 94.1 & 44 \\
        \cite{DBLP:journals/tip/BarathH18} + dr & 88.2 & 87.2 & 62 \\
        \bottomrule
    \end{tabular}
    \caption{\textbf{Comparison on ETH 3D.} Pose AUC (\%) at $5^\circ$ for every monocular depth estimator. Correspondences and ground truth are identical across methods; each method uses its own tuned inlier threshold. "+dr" means with depth-aware refinement, rows without "+dr" do not use it. $\tau$ is runtime. Best results for each depth predictor are in bold. The best result across all predictors is underlined.}
    \label{tab:1833_ETH}
\end{table}

\subsection{Variance across seeds}

We here evaluate the robustness of the performance of the solvers to the changing random seeds. Table~\ref{tab:seeds} presents the worst and the best value of AUC@5$^\circ$, out of 4 random seeds. A seed permutes each pair's correspondences, influencing the sampling of the robust estimator. Correspondences, depths and thresholds stay fixed. The final numbers are averaged over all depth estimators. The results are measured over the first 20 image pairs from each dataset. Therefore, the numbers differ significantly from the ones presented in the previous experiments.

The results show that the our solver without depth-aware refinement is the most stable with respect to the random seed variance. Furthermore, even the worst seed of ours beats the best seed of \cite{yu2025madpose} on all datasets, and that of \cite{kocurvik2025reposed} on ScanNet.

\begin{table}[]
    \centering
    \begin{tabular}{c|c c c }     	
\toprule
Method & ScanNet & PhotoTourism & ETH3D
\\
\midrule
ours & 53.8 / 53.9 & 84.2 / 85.0 & 98.3 / 98.3
\\
ours + dr & 
51.2 / 51.5 & 
82.6 / 87.4 & 
96.6 / 96.9
\\
\cite{yu2025madpose} & 
51.1 / 52.3 & 
72.6 / 78.0 & 
96.9 / 97.0
\\
\cite{kocurvik2025reposed} & 
52.2 / 52.6 & 
82.3 / 84.6 & 
98.5 / 98.6
\\
\cite{nister2004} & 
53.5 / 53.5 & 
78.8 / 78.8 & 
98.0 / 98.0
\\
\cite{DBLP:journals/tip/BarathH18} & 
51.2 / 53.1 & 
80.6 / 80.7 & 
88.6 / 98.4
\\
\cite{DBLP:conf/eccv/HrubyPB24} &
30.8 / 32.5 & 
36.8 / 41.1 & 
27.0 / 34.2
\\
\bottomrule
    \end{tabular}
    \caption{\textbf{Robustness to random seed variance.} AUC@5$^\circ$ of the worst / best out of 4 random seeds, averaged over all depth estimators. Measured on the first 20 image pairs of ScanNet / PhotoTourism / ETH3D. "+dr" means that the depth-aware refinement was used, rows without "+dr" do not use it.  }
    \label{tab:seeds}
\end{table}

\end{document}